\documentclass[10pt,twocolumn,letterpaper]{article}
\usepackage{authblk}

\usepackage[pagenumbers]{cvpr}
\usepackage[letterpaper,margin=1in,bottom=1.03in,includefoot,footskip=18pt]{geometry}
\usepackage{booktabs}

\usepackage{caption} 

\usepackage{stfloats}
\usepackage{float}
\usepackage{tabularx}

\definecolor{cvprblue}{rgb}{0.21,0.49,0.74}
\usepackage[pagebackref,breaklinks,colorlinks,allcolors=cvprblue]{hyperref}

\title{OccSum: Occurrence-Based Keyframe Selection for Video Summarization}

\author{Zhengyang Lu}
\author{Shirin Salehi}
\author{Paul Zheng}
\author{Anke Schmeink}
\affil{Chair of Information Theory and Data Analytics (INDA), RWTH Aachen University}
\hypersetup{
  pdftitle={OccSum: Occurrence-Based Keyframe Selection for Video Summarization},
  pdfauthor={Zhengyang Lu, Shirin Salehi, Paul Zheng, Anke Schmeink},
  pdfsubject={Video summarization and question-independent keyframe selection for vision-language models}
}

\begin{document}
\maketitle
\begin{abstract}
Video summarization seeks compact keyframes that retain content and temporal organization across a video. We introduce OccSum, a training-free framework that constructs reusable video memory to organize video scenes and extract keyframes for downstream question answering. Two-stage HDBSCAN groups frozen visual descriptors without prescribing the cluster count. Temporal decomposition then forms occurrences: continuous appearances of each visual group on the sampled timeline. Occurrence representatives are supplemented by local detail selected through changes in cluster-relative membership strength. The resulting memory supports adaptive full readout and coverage-first readout under a frame budget. On Video-MME with Qwen3-VL-8B, full readout achieves 58.67\% mean per-video compression of the uncapped nominal 1-fps candidate pool at 68.52\% accuracy, comparable to the capped 1-fps Dense baseline's 68.44\%. Under a 64-frame cap across three VideoQA benchmarks and four VLMs, OccSum outperforms Uniform in 9/12 model--benchmark combinations, with a mean gain of 0.76 percentage points across all 12, and exceeds each evaluated question-aware selector in 8/12 combinations. Results on two multi-question benchmarks support reusing one summary for different questions; a four-video efficiency case study further shows latency benefits from compatible video-prefix reuse. These results support compact, reusable video summarization on the evaluated tasks.
\end{abstract}

\section{Introduction}
\label{sec:introduction}

Large vision-language models (VLMs) connect visual encoders with language models through learned interfaces~\cite{occsum_li2023blip2,occsum_liu2023visualinstruction}, supporting video descriptions and question answering~\cite{occsum_maaz2024videochatgpt,llavavideo}. Recent Qwen-VL~\cite{qwen25vl,qwen3vl} and InternVL~\cite{internvl35} models accommodate increasingly long visual inputs. Reported video-input settings range from 64 frames for LLaVA-Video-7B~\cite{llavavideo} to 2,048 frames for Qwen3-VL~\cite{qwen3vl}. Processing long videos remains costly: even at 1~fps, a twenty-minute video corresponds to 1,200 frames.

A common approach to reduce this burden is uniform temporal sampling, but under a fixed frame budget, the gaps between selected frames grow with video length. Brief events may fall between selected frames and therefore be missed. Content-adaptive keyframe selection~\cite{maxinfo,lmske} aims to construct a compact input by selecting informative frames across the video, reducing redundancy while retaining useful temporal coverage.

Training-free content-adaptive selectors may use a downstream question or video content alone (Sec.~\ref{sec:related_work}). Question-dependent scoring or selection may need to be repeated for new questions even when visual features or an index are cached. In contrast, question-agnostic methods select frames once for reuse across questions. We study this question-agnostic setting: original frames are selected without questions, answer options, or feedback from the answering model. For fixed preprocessing and readout settings, the summary can serve multiple questions and different VLMs through their existing visual-input interfaces. Within a fixed VLM and prompt configuration, compatible inference engines can also reuse the same processed video prefix's key-value cache across questions~\cite{promptcache}.

We introduce OccSum, a question-independent video memory that combines global semantic grouping with temporal continuity. Each semantic group is decomposed into maximal contiguous occurrences on the sampled timeline. Each occurrence provides a representative and an interval for local refinement, retaining its parent cluster label and temporal boundaries.

We form these semantic groups with HDBSCAN~\cite{hdbscan2013,hdbscan} on frozen visual descriptors. It infers the cluster count and returns noise labels and graded membership strengths. A second HDBSCAN pass revisits only frames labeled as noise by the first pass, using less restrictive support parameters to recover additional small groups while preserving primary assignments. Repeated visual appearances provide density support in descriptor space. Within each occurrence, membership strengths summarize the frames' association with their parent visual group across density scales. We track changes in this association to supplement the medoid with local observations. This reuses the grouping signal to select local detail without a separate learned scoring model or shot-boundary detector.

The same memory supports adaptive full readout and coverage-first budgeted selection. The latter prioritizes semantic-group coverage, occurrence coverage, and then local detail. The occurrence intervals and representatives support standalone video organization and summarization, while both readouts return original frames chronologically for existing VLMs.

We assess downstream utility through VideoQA, comparing full readout with Dense on Video-MME~\cite{videomme} using Qwen3-VL-8B, a 2,048-frame input cap, and method-specific sampling. We also compare budgeted summaries under a 64-frame cap across four VLMs on Video-MME, NExT-QA~\cite{nextqa}, and EgoSchema~\cite{egoschema}, using EgoSchema Full for aggregate comparisons and also reporting its public subset. Our contributions are threefold:

\begin{itemize}
  \item \textbf{Occurrence-based video memory.} We decompose global feature groups into contiguous occurrences with temporal intervals, representatives, and local refinement candidates. The memory supports standalone video organization and summarization, with adaptive full and coverage-first budgeted readouts supplying reusable, question-agnostic VLM input.
  \item \textbf{Density-guided construction and refinement.} Two-stage HDBSCAN recovers residual groups without changing primary assignments. Within each occurrence, temporal scans reuse changes in cluster-relative membership strength to supplement its medoid with local detail.
  \item \textbf{Compression and cross-VLM effectiveness.} On Video-MME with Qwen3-VL-8B, OccSum's full readout achieves 58.67\% mean per-video algorithm compression while retaining QA accuracy comparable to Dense. Under a 64-frame cap, it improves over Uniform in 9/12 model--benchmark combinations and exceeds each evaluated question-aware selector in most combinations, using one fixed construction configuration.
\end{itemize}
\section{Related work}
\label{sec:related_work}

We review keyframe selection, video summarization, and memory-based video understanding, distinguishing question dependence, temporal organization, and integration with the answering model. Here, training-free denotes selection without additional task-specific training or fine-tuning; any pretrained components retain their existing weights.

\subsection{Question-aware keyframe selection}

Recent training-free question-aware methods use a text query to allocate a limited frame budget to relevant evidence~\cite{aks,bolt,adaq}. BOLT uses query-guided inverse transform sampling to balance relevance with contextual diversity~\cite{bolt}, while AdaQ adapts a quasi-Gaussian sampling distribution using the variance of frame-query similarities~\cite{adaq}. MDP$^3$ combines query-conditioned similarities with determinantal subset selection and uses a sequential decision formulation with dynamic programming to allocate frames across segments~\cite{occsum_sun2025mdp3}. Its objective explicitly accounts for query relevance, diversity, and temporal sequence.

Other approaches adapt where or at what granularity to search. FOCUS treats short temporal clips as arms in a bandit formulation and allocates query-relevance evaluation to promising or uncertain regions~\cite{focus}. VideoTree applies K-means to visual features and captions cluster representatives; query-relevance feedback adapts the cluster count and refines relevant branches, producing selected captions for LLM answering~\cite{videotree}.

When one video is paired with multiple questions, query-dependent scoring or selection may need to be revisited even if visual features are cached. OccSum constructs and reads its memory independently of questions, producing original keyframes before answering begins. It can therefore serve as a separate video-summary input to a VLM without requiring caption generation or a question-driven search loop.

\subsection{Question-agnostic video summarization}

Question-agnostic methods construct summaries without a downstream question. VSUMM clusters frame color features for static summaries~\cite{occsum_avila2011vsumm}; seqDPP models diversity sequentially~\cite{occsum_gong2014seqdpp}; and kernel temporal segmentation (KTS) optimizes contiguous segments using feature-space consistency~\cite{occsum_potapov2014category}. Earlier multi-episode summarization combines global visual classes with contiguous temporal shots~\cite{occsum_yahiaoui2001multiepisode}.

The question-agnostic first stage of KTV clusters DINOv2 frame features with K-means, selects the frame nearest each centroid, and orders the representatives chronologically~\cite{occsum_song2026ktv}. Its full pipeline also includes question-aware token allocation, so question independence applies specifically to its frame-selection stage. KTV and VideoTree both use K-means for visual grouping, whereas OccSum uses HDBSCAN to extract groups from density structure without prescribing the final cluster count. Noise labels and membership strengths additionally support residual recovery and local refinement.

LMSKE uses an additional pretrained shot-boundary network, TransNetV2~\cite{transnetv2}, to partition a video into shots before adaptively clustering CLIP frame features within each shot~\cite{lmske}. It selects the cluster count using the silhouette coefficient, filters representative frames for redundancy, and concatenates them in temporal order.

DYTO incorporates temporal distance into feature-based hierarchical clustering and then samples frames from the resulting clusters before token merging~\cite{occsum_zhang2025dyto}.

Global MaxInfo selects frames by a maximum-volume criterion in visual feature space, without explicitly modeling temporal continuity in that criterion~\cite{maxinfo}. Our experiments evaluate this global version.

Whereas LMSKE partitions time before clustering and global MaxInfo directly selects a subset across the video, OccSum first forms semantic groups across the full video and then decomposes them along the timeline. The resulting occurrence boundaries follow changes in cluster assignments, providing continuous units for representative selection and local refinement without a separate pretrained shot-boundary detector.

\subsection{Compression and memory for long videos}

Long-video systems also manage input cost through compressed representations and structured memory. LongVU combines redundant-frame removal with adaptive spatial token compression~\cite{occsum_shen2025longvu}. MovieChat consolidates visual tokens from short-term into long-term memory~\cite{occsum_song2024moviechat}. VideoAgent stores segment descriptions and object-occurrence records, then retrieves evidence through query-driven tool use~\cite{occsum_fan2025videoagentmemory}.

In OccSum, both memory construction and readout are question-independent, yielding a fixed chronological summary for a given video, preprocessing configuration, and readout setting. The selected source frames enter the answering VLM through its existing visual-input pipeline.

\section{Method}
\label{sec:method}

\begin{figure*}[t]
\centering
\includegraphics[width=\linewidth,alt={OccSum workflow: build a video memory by grouping and refining temporal occurrences, select keyframes using either of two readouts, and answer questions with the selected frames.}]{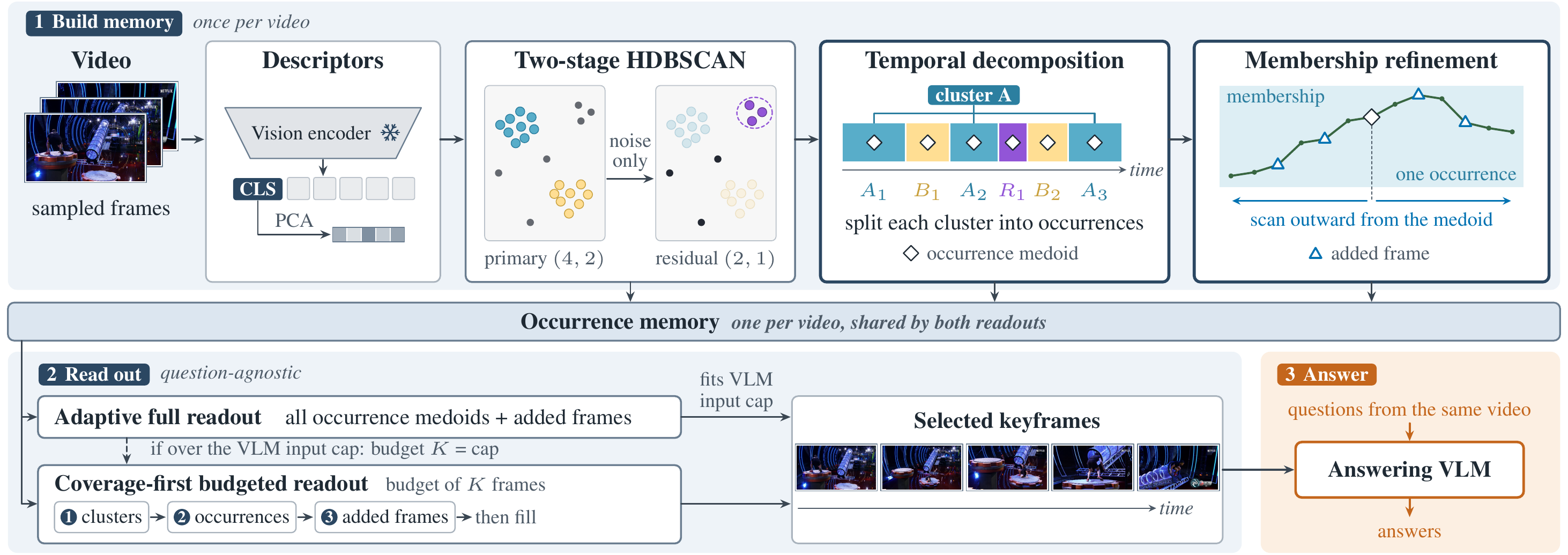}
\caption{\textbf{OccSum overview.}
(1)~\textbf{Build memory.}
The main configuration uses projected CLS embeddings from a frozen vision
encoder, with $\ell_2$ normalization before and after PCA. Two-stage HDBSCAN
clusters the resulting descriptors, with the second pass restricted to
first-pass noise. Temporal decomposition splits clusters into contiguous
occurrences (Fig.~\ref{fig:recurrences}). Outward scans from each occurrence
medoid add frames based on changes in membership strength.
(2)~\textbf{Read out.}
Both question-agnostic readouts share the same occurrence memory. Adaptive
full readout returns all candidate frames if they fit the VLM input cap and
otherwise invokes budgeted readout with $K$ set to the cap. Budgeted readout
prioritizes cluster coverage, occurrence coverage, and local detail, then
fills unused slots with unselected sampled frames.
(3)~\textbf{Answer.}
Only the answering VLM receives the questions. With a fixed readout, the
same chronological keyframe sequence can be reused across questions about
the same video.}
\label{fig:overview}
\end{figure*}

OccSum constructs a video summary through global semantic grouping, top-down temporal decomposition, and occurrence-level keyframe selection (Fig.~\ref{fig:overview}). Frozen frame descriptors determine the semantic groups. Each group is then split into contiguous occurrences, whose representatives are supplemented by membership-guided refinement. Full and budgeted readout operate on this memory without access to questions, answer options, or feedback from the answering VLM.

\subsection{Frame descriptors and semantic grouping}
\label{sec:semantic_grouping}

Let $\mathcal{V}=\{(I_t,\tau_t)\}_{t=1}^{T}$ denote chronologically sampled frames and their original timestamps. Each frozen feature-extraction pipeline produces one descriptor $x_t$ per frame. For CLIP ViT~\cite{clip}, we use the CLS-based image embedding after its pretrained visual projection (see Appendix~\ref{sec:alternative_descriptors} for the LLaVA-Video and standalone SigLIP2 pipelines). Semantic groups collect frames that are similar in this pretrained visual embedding space.

Before PCA, a fixed preprocessing map gives $\widetilde{x}_t=g_{\mathrm{pre}}(x_t)$: $g_{\mathrm{pre}}$ is $\ell_2$ normalization in the main configuration and the identity when pre-PCA normalization is disabled. We reduce dimensionality and normalize the resulting descriptors:
\begin{equation}
 z_t=\operatorname{norm}\!\left(W_d^{\top}(\widetilde{x}_t-\mu)\right),
 \qquad d_{\mathrm{target}}=24,
 \label{eq:descriptor}
\end{equation}
Here, $\operatorname{norm}$ denotes $\ell_2$ normalization, $\mu$ is the video-level mean of $\{\widetilde{x}_t\}_{t=1}^{T}$, and $W_d$ is the PCA basis computed from these centered descriptors. The retained dimension $d$ targets 24 and is capped by the available sample and feature dimensions. Both clustering passes and medoid selection operate on $z_t$. The main experiments use CLIP-L/14 features, pre-PCA $\ell_2$ normalization, and GPU randomized PCA. Appendix~\ref{sec:configuration_sensitivity} evaluates removing pre-PCA normalization and using full-SVD solvers.

We use HDBSCAN~\cite{hdbscan2013,hdbscan} to extract an unknown number of groups from the normalized PCA descriptors $\{z_t\}_{t=1}^{T}$, identify residual noise, and provide membership strengths. Both passes use these visual descriptors without temporal coordinates; temporal continuity is imposed during occurrence decomposition.

\paragraph{Primary grouping.}
The first HDBSCAN pass processes all $T$ reduced descriptors $z_t$ using Euclidean distance and excess-of-mass cluster selection. In our default configuration, we set the minimum cluster size to 4 and the neighborhood-size parameter for local density estimation to 2. The former specifies the minimum number of supporting frames per cluster, while the latter controls the conservativeness of clustering. The pass returns a cluster label $c_t^{(1)}$, or the noise label $-1$, together with a membership strength $p_t^{(1)}$ for each frame. Cluster support counts frames across the video, including separate appearances; occurrence decomposition provides the temporal boundaries.

\paragraph{Residual recovery.}
Let $\mathcal{N}_1=\{t:c_t^{(1)}=-1\}$ contain initially unassigned frames. We apply a second HDBSCAN pass only to $\{z_t:t\in\mathcal{N}_1\}$, with a minimum cluster size of 2 and a neighborhood-size parameter of 1, and map its labels and strengths back to the original sampled timeline. Recovered clusters receive distinct identifiers; primary assignments are unchanged. The smaller support requirement and less conservative density setting allow additional small groups to enter the representation, including some brief or infrequent content. A pass with fewer than two frames is skipped because it cannot form a non-singleton group under the minimum cluster-support requirement; requested support parameters are clipped to the available frame count for very small pools.

\subsection{Temporal occurrences and memory}
\label{sec:occurrence_memory}

We decompose the combined primary and recovered assignments into contiguous runs on the original sampled timeline. Because the residual pass relaxes the clustering support requirements, we require each recovered run to contain at least two consecutive sampled frames, the smallest run length providing temporal support beyond an isolated frame. Single-frame recovered runs are returned to noise to limit isolated fragments in the memory. Primary-pass runs are exempt because their parent groups were established under stricter support requirements.

Let $c_t$ denote the final label after combining the two passes and filtering recovered runs. Primary frames keep $c_t=c_t^{(1)}$; retained recovered frames receive their remapped residual-cluster labels; unresolved or filtered frames have $c_t=-1$. For each assigned frame, $p_t$ is the strength returned by its assigning pass: $p_t=p_t^{(1)}$ for primary frames, and the residual-pass strength for retained recovered frames.

\begin{samepage}
An occurrence $o$ is a \emph{maximal contiguous run} with the same non-noise label. Let $s_o$ and $e_o$ be its inclusive start and end indices on the sampled timeline, and $c(o)$ its parent cluster label:
\begin{equation}
 o=[s_o,e_o],\qquad c_t=c(o)\quad\forall t\in[s_o,e_o].
 \label{eq:occurrence}
\end{equation}
\par\end{samepage}
Any existing neighboring index ($s_o-1$ or $e_o+1$) must have a different label or remain unassigned. Continuity is checked on the original sampled sequence, so removing noise never closes a temporal gap. For example, $A,A,B,B,A,A$ yields two occurrences for cluster $A$ and one for cluster $B$. Retained occurrences partition assigned frames; unresolved frames remain recorded as noise.

\begin{figure*}[t]
\centering
\includegraphics[width=\linewidth,alt={A timeline of clustering, selected frames, membership strength, and residual recovery. Five frames show three appearances of cluster C5, a primary tube entrance, and a recovered tube exit.}]{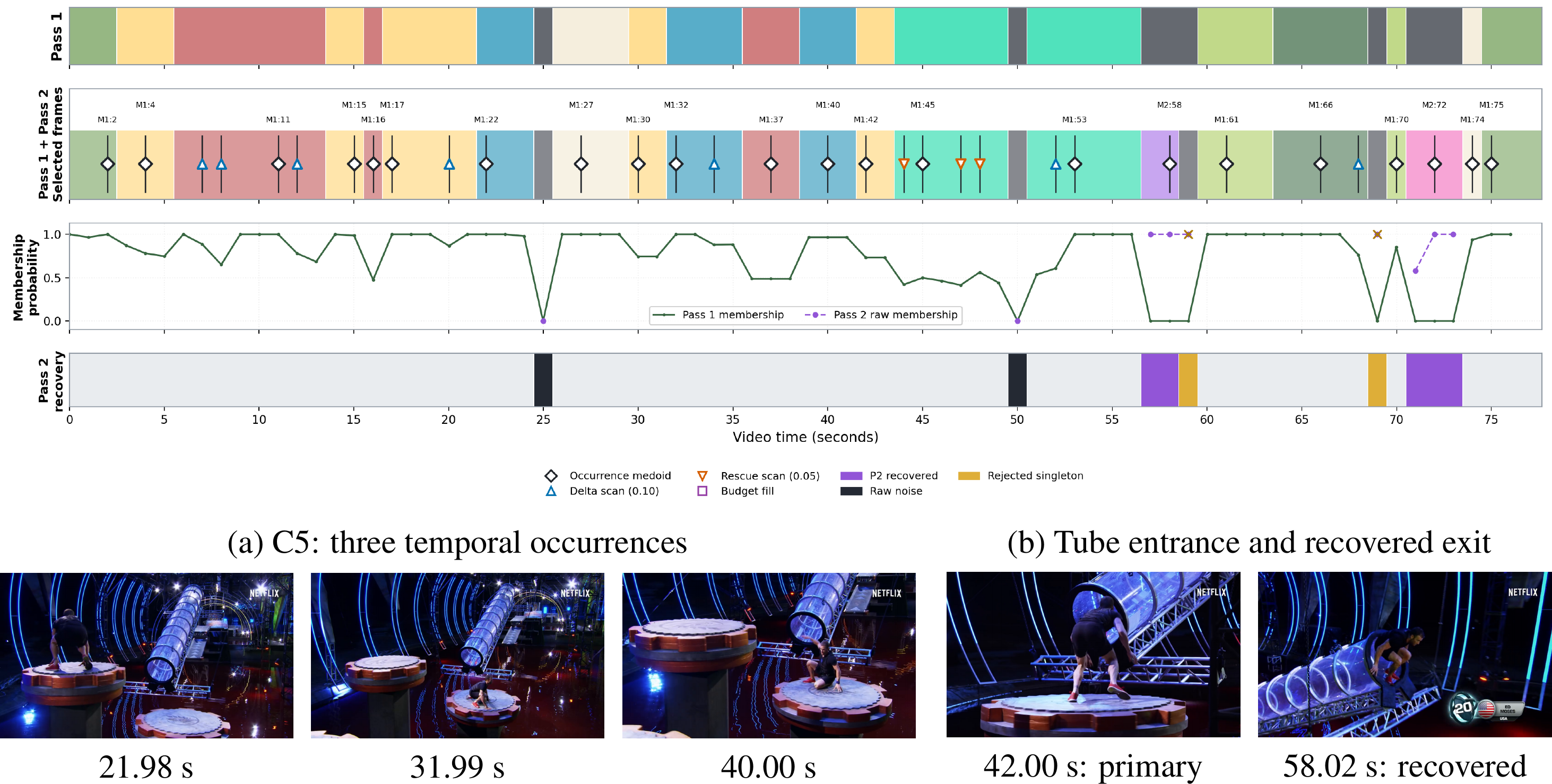}
\caption{\textbf{Temporal decomposition and residual recovery.} Recorded $K=32$ example with CLIP-L/14, PCA24, and grouping passes $(4,2)\!\rightarrow\!(2,1)$. (a) C5 links related scene views across three separate intervals with different participant positions and action states. Temporal decomposition assigns each interval its own occurrence and medoid, preserving these distinct local scene contexts; the 31.99 s frame is also the global cluster medoid. (b) A primary medoid shows the participant approaching the tube entrance, while a recovered medoid captures the exit at 58.02 s. This example uses separate pass quotas; benchmark experiments use pooled allocation (Sec.~\ref{sec:readout}).}
\label{fig:recurrences}
\end{figure*}

Global clustering can associate visually related frames from temporally separated parts of a video. Occurrence decomposition preserves each contiguous appearance as a separate interval while retaining its shared visual-group identity, as illustrated in Fig.~\ref{fig:recurrences}.

\begin{samepage}
Each occurrence and retained semantic cluster has a representative frame defined by the same cosine-medoid rule. For a nonempty frame-index set $A$,
\begin{equation}
 m(A)=\arg\max_{i\in A}\sum_{j\in A}z_i^{\top}z_j.
 \label{eq:medoid}
\end{equation}
\end{samepage}
Ties select the earliest index. We store the occurrence medoid $m_o=m(o)$ and also compute a global cluster medoid $m_c=m(A_c)$ where $A_c$ contains all retained frame indices belonging to cluster $c$. Global medoids support compact semantic-group coverage, while occurrence medoids represent continuous local intervals within a group.

The memory records each occurrence's inherited cluster label, boundaries, medoid, and source-frame references, together with timestamps, membership strengths, and clustering-pass provenance. Cluster labels allow the readout to account for semantic-group coverage, while occurrence intervals define the units for local selection. Figure~\ref{fig:recurrences} illustrates the separate temporal appearances of C5 through their occurrence representatives, alongside a recovered tube-exit view. We next augment each occurrence with refinement candidates.

\subsection{Membership-guided local refinement}
\label{sec:refinement}

\paragraph{Membership strength.}
For an assigned frame, the stored strength $p_t\in[0,1]$ is the HDBSCAN output from its assigning pass, as defined in Sec.~\ref{sec:occurrence_memory}~\cite{hdbscan,hdbscan_membership}. It normalizes the frame's point-exit level in the condensed density hierarchy by the end level of its selected cluster. Higher values indicate stronger persistence across density scales relative to that cluster. Appendix~\ref{sec:membership_strength_details} gives the exact normalization.

\paragraph{Why membership changes.}
Repeated visual appearances provide density support in descriptor space. Along an occurrence, the cluster label stays fixed while membership can vary between more and less strongly supported visual configurations. Changes in pose, viewpoint, or visible detail can shift this association. We therefore use these changes to select additional observations that complement the medoid, reusing the existing clustering output.

\begin{samepage}
\paragraph{Temporal anchor scanning.}
Starting from the occurrence medoid $m_o$, we scan independently toward
the start $s_o$ and the end $e_o$ of the occurrence. For each direction,
we initialize the anchor $a$ at $m_o$ and record accepted frames in scan
order. A scanned frame $t$ is accepted when
\begin{equation}
 |p_t-p_a|\geq\delta,\qquad\delta=0.10.
 \label{eq:membership_scan}
\end{equation}
\par\end{samepage}
After acceptance, $a\leftarrow t$ for that direction. Thus, either an increase or a decrease in strength can trigger selection. The anchor remains fixed until a frame is accepted, so gradual changes can trigger selection once the difference from that anchor reaches the threshold. Visual representativeness determines the occurrence medoid that initializes the scan, while membership differences govern subsequent anchor acceptance.

If an entire direction yields no candidate at $\delta$, we restart that direction from the medoid with threshold $\delta/2=0.05$. This rescue scan is performed only for directions with no primary-threshold hit; it does not restart after each locally flat interval. A direction with no hit at either threshold contributes no additional frame. Denote the resulting ordered chains by $B_o^{-}$ and $B_o^{+}$.

A worked scanning example is provided in Appendix~\ref{sec:temporal_scan_example}.

\paragraph{Within-occurrence comparisons.}
Membership strengths $p_t$ are computed in the assigning clustering pass and then read along the timeline; we do not refit a density model within each occurrence. All comparisons remain within one occurrence, sharing a parent cluster and its normalization scale.

\subsection{Full and budgeted readout}
\label{sec:readout}

Both readouts share a budget-independent memory. Budgeted allocation prioritizes semantic-group coverage, occurrence coverage, then local detail. Longer occurrences receive priority through temporal extent, while refinement requires available candidates (Appendices~\ref{sec:duration_prior} and~\ref{sec:budget_allocation}).

\paragraph{Full readout.}
Collect all occurrence representatives and refinement candidates:
\begin{equation}
 \mathcal{F}=\bigcup_{o}\left(\{m_o\}\cup B_o^{-}\cup B_o^{+}\right).
 \label{eq:full_readout}
\end{equation}
If no occurrence survives, set $\mathcal{F}=\{1,\ldots,T\}$; otherwise, unresolved noise is excluded. Given reader cap $H$, adaptive readout returns $\mathcal{F}$ when $|\mathcal{F}|\leq H$, and invokes budgeted readout with $K=H$ on the same memory otherwise. Here $H=2{,}048$ for the main Video-MME experiment. The constructed candidate count determines whether the reader cap triggers budgeted readout.

\paragraph{Budgeted readout.}
For $K>0$, set $k=\min(K,T)$. Let $O$ count retained occurrences and $C$ their parent clusters ($C\leq O$). Pool primary and recovered occurrences. Temporal distances use sampled indices; under uniform sampling, frame count proxies duration. Selection follows three regimes.

\textbf{Semantic coverage ($k<C$).} Select the global medoids of the $k$ largest retained clusters.

\textbf{Occurrence coverage ($C\leq k<O$).} Select every global cluster medoid, then add medoids of uncovered occurrences in decreasing order of temporal length until $k$ frames are selected.

\textbf{Local refinement ($k\geq O$).} Select every occurrence medoid, then advance its candidate chains according to remaining temporal span. At each step, choose the occurrence with the largest total remaining span over sides with available candidates, and advance its larger-span side. Update the selected frontier and priority after each accepted frame.

If candidates are exhausted, fill unused slots with unselected source frames by temporal farthest-first completion~\cite{occsum_gonzalez1985clustering}; these frames may include unresolved noise. When no occurrence exists, select uniformly in time; when $K\geq T$, return all sampled frames. Budgeted readout therefore returns exactly $\min(K,T)$ distinct frames and may include frames outside $\mathcal{F}$. Its selections need not be nested across budgets. Appendix~\ref{sec:budget_allocation} specifies priorities and tie rules.

Coverage concerns the constructed memory: $k\geq C$ covers every retained cluster, and $k\geq O$ every retained occurrence. Both modes return deduplicated original frames chronologically through a VLM's existing visual-input interface; source timestamps remain in memory. With video, preprocessing, and readout fixed, summaries are reusable across questions.

\section{Experiments}
\label{sec:experiments}

\subsection{Experimental setup}

\paragraph{Evaluation protocol.}
We report single-run multiple-choice accuracy on Video-MME~\cite{videomme}, EgoSchema~\cite{egoschema}, and NExT-QA~\cite{nextqa}, using Qwen3-VL-8B~\cite{qwen3vl}, Qwen2.5-VL-7B~\cite{qwen25vl}, LLaVA-Video-7B~\cite{llavavideo}, and InternVL3.5-8B~\cite{internvl35}. Avg-3 averages Video-MME Overall, EgoSchema Full, and NExT-QA; these define the 12 model--benchmark combinations. We compare Uniform, question-independent global MaxInfo~\cite{maxinfo} and LMSKE~\cite{lmske}, and question-aware BOLT~\cite{bolt} and AdaQ~\cite{adaq}. These comparisons test whether a reusable summary retains useful evidence under the same answering model and frame cap; we evaluate BOLT with a 64-frame budget.

\paragraph{Implementation.}
We fix CLIP-L/14 descriptors, GPU randomized PCA24 with pre/post-L2 normalization, and HDBSCAN passes $(4,2)\!\rightarrow\!(2,1)$ across models and datasets. Full readout uses Qwen3-VL-8B on Video-MME with a 2,048-frame reader cap; budgeted evaluation uses $K=64$. Appendix~\ref{sec:eval_scope} provides dataset sizes, model interfaces, and input accounting.

\subsection{Full readout on Video-MME}
\label{sec:full_readout_experiment}

\newsavebox{\fullreadouttable}
\begin{lrbox}{\fullreadouttable}
\begin{minipage}{\columnwidth}
\captionsetup{type=table}
\centering
\caption{\textbf{Full readout on Video-MME (Qwen3-VL-8B).} Overall mean input frames, accuracy (\%), and mean per-video compression (\%). Best/second-best accuracy is bold/underlined. MaxInfo: global, $r=8$. Sampling details: Appendix~\ref{sec:adaptive_sampling}; complete results: Appendix~\ref{sec:adaptive_complete}.}
\label{tab:adaptive}
\setlength{\tabcolsep}{4pt}
\renewcommand{\arraystretch}{1.12}
\begin{tabular*}{\linewidth}{@{\extracolsep{\fill}}lrrr@{}}
\toprule
Method & Frames & Acc. & Comp. \\
\midrule
Dense & 870.28 & \underline{68.44} & 0.00 \\
MaxInfo ($\tau=0.10$) & 389.20 & 68.37 & 29.40 \\
LMSKE & 204.93 & 64.78 & 78.25 \\
\textbf{OccSum} & 404.84 & \textbf{68.52} & 58.67 \\
\bottomrule
\end{tabular*}
\par\smallskip\begin{minipage}{\linewidth} Dense's 0\% denotes no additional algorithmic selection; its sampling-cap reduction is excluded.\end{minipage}
\end{minipage}
\end{lrbox}

\begin{table*}[!t]
\centering
\caption{\textbf{Budgeted summarization across four VLMs.} Accuracy (\%) at $K=64$; OccSum uses pre/post-L2. QI: question-independent. Avg-3 averages Video-MME Overall, EgoSchema Full, and NExT-QA; $\Delta$ is its gain over Uniform. Bold/underline mark best/second-best per model, including ties.}
\label{tab:main}
\setlength{\tabcolsep}{4pt}
\renewcommand{\arraystretch}{1.00}
\begin{tabular*}{\linewidth}{@{\extracolsep{\fill}}lcrrrrrrrrr@{}}
\toprule
Method & QI & \multicolumn{4}{c}{Video-MME} & \multicolumn{2}{c}{EgoSchema} & NExT-QA & Avg-3 & $\Delta$ \\ \cmidrule(lr){3-6}\cmidrule(lr){7-8} & & Overall & Short & Medium & Long & 500 & Full & & & \\
\midrule
\multicolumn{11}{@{}c@{}}{\textit{Answering VLM: }\textbf{Qwen3-VL-8B}} \\
Uniform & Yes & 67.04 & \underline{79.33} & 65.67 & 56.11 & \underline{69.00} & \underline{69.57} & \underline{83.49} & 73.36 & -- \\
AdaQ & No & \underline{68.30} & 78.67 & \underline{67.22} & \textbf{59.00} & 68.60 & 69.33 & 83.23 & \underline{73.62} & +0.25 \\
BOLT & No & 67.85 & 78.33 & 66.78 & \underline{58.44} & \textbf{69.40} & 69.31 & 82.89 & 73.35 & -0.01 \\
MaxInfo & Yes & 66.96 & 79.00 & 65.67 & 56.22 & 68.20 & 69.55 & \textbf{83.53} & 73.35 & -0.02 \\
LMSKE & Yes & 64.04 & 72.89 & 62.67 & 56.56 & 57.60 & 60.19 & 80.74 & 68.32 & -5.04 \\
\textbf{OccSum} & Yes & \textbf{68.44} & \textbf{80.00} & \textbf{67.33} & 58.00 & 68.80 & \textbf{69.77} & 83.27 & \textbf{73.83} & +0.46 \\
\midrule
\multicolumn{11}{@{}c@{}}{\textit{Answering VLM: }\textbf{Qwen2.5-VL-7B}} \\
Uniform & Yes & 61.78 & 72.67 & 61.44 & 51.22 & 59.60 & 58.64 & 81.61 & 67.34 & -- \\
AdaQ & No & 63.33 & \underline{74.44} & 62.00 & 53.56 & 59.40 & \textbf{58.89}$^{\dagger}$ & \textbf{81.93} & \textbf{68.05} & +0.71 \\
BOLT & No & \textbf{63.96} & \textbf{74.56} & \underline{63.22} & \textbf{54.11} & \underline{59.80} & 58.54$^{\dagger}$ & 81.61 & \underline{68.04} & +0.70 \\
MaxInfo & Yes & 62.78 & 73.56 & 62.00 & 52.78 & 59.20 & \underline{58.84} & \underline{81.73} & 67.78 & +0.44 \\
LMSKE & Yes & 60.59 & 68.33 & 61.22 & 52.22 & 47.20 & 48.68$^{\dagger}$ & 79.34 & 62.87 & -4.47 \\
\textbf{OccSum} & Yes & \underline{63.74} & 73.22 & \textbf{64.00} & \underline{54.00} & \textbf{60.80} & 58.46 & 81.55 & 67.91 & +0.57 \\
\midrule
\multicolumn{11}{@{}c@{}}{\textit{Answering VLM: }\textbf{LLaVA-Video-7B}} \\
Uniform & Yes & 64.04 & 75.11 & 61.78 & 55.22 & 54.00 & 53.95 & 83.93 & 67.30 & -- \\
AdaQ & No & \textbf{64.78} & \textbf{76.22} & 62.78 & \underline{55.33} & 55.20 & 54.60 & 83.87 & 67.75 & +0.45 \\
BOLT & No & 64.44 & \underline{75.67} & \textbf{63.56} & 54.11 & \textbf{60.00} & \underline{57.42} & 83.65 & \underline{68.50} & +1.20 \\
MaxInfo & Yes & 62.52 & 74.22 & 60.67 & 52.67 & 57.60 & 57.15 & \textbf{84.03} & 67.90 & +0.59 \\
LMSKE & Yes & 61.33 & 71.78 & 59.33 & 52.89 & 47.20 & 47.47 & 82.03 & 63.61 & -3.70 \\
\textbf{OccSum} & Yes & \underline{64.59} & 75.11 & \underline{63.11} & \textbf{55.56} & \underline{58.80} & \textbf{57.72} & \underline{83.97} & \textbf{68.76} & +1.46 \\
\midrule
\multicolumn{11}{@{}c@{}}{\textit{Answering VLM: }\textbf{InternVL3.5-8B}} \\
Uniform & Yes & 65.48 & \textbf{78.00} & 64.44 & 54.00 & 62.80 & 60.33 & 83.21 & 69.67 & -- \\
AdaQ & No & \underline{66.22} & 77.00 & \underline{65.00} & \textbf{56.67} & \underline{63.20} & \textbf{60.56} & \underline{83.49} & \underline{70.09} & +0.42 \\
BOLT & No & 65.78 & 76.56 & 64.67 & \underline{56.11} & \textbf{64.00} & \underline{60.50} & 83.09 & 69.79 & +0.12 \\
MaxInfo & Yes & 63.26 & 76.89 & 60.22 & 52.67 & \underline{63.20} & 60.29 & 83.33 & 68.96 & -0.71 \\
LMSKE & Yes & 63.37 & 74.00 & 63.44 & 52.67 & 57.20 & 53.45 & 81.10 & 65.97 & -3.70 \\
\textbf{OccSum} & Yes & \textbf{66.63} & \underline{77.56} & \textbf{67.00} & 55.33 & \textbf{64.00} & 60.45 & \textbf{83.59} & \textbf{70.22} & +0.55 \\
\bottomrule
\end{tabular*}
\par\smallskip\begin{minipage}{\linewidth} $^{\dagger}$Full-set server submissions include fallback answers (Appendix~\ref{sec:eval_scope}); OccSum has none.\end{minipage}
\end{table*}

OccSum reduces input while retaining accuracy comparable to Dense (Table~\ref{tab:adaptive}): 68.52\% versus 68.44\%, using 404.84 versus 870.28 mean frames. Its mean per-video algorithm compression is 58.67\%. Dense uses a capped nominal 1-fps linspace grid; adaptive selectors operate on uncapped fixed-stride candidates before applying the reader cap. MaxInfo provides a nearby accuracy--input operating point, while LMSKE compresses more at lower accuracy. Sampling details appear in Appendix~\ref{sec:adaptive_sampling}, duration breakdowns in Appendix~\ref{sec:adaptive_complete}, and MaxInfo's parameter sensitivity in Appendix~\ref{sec:maxinfo_sensitivity}.

\par\medskip\noindent\usebox{\fullreadouttable}\par\medskip

At OccSum's per-video output counts, Uniform obtains 68.59\% versus OccSum's 68.52\% (Appendix~\ref{sec:matched_count_details}, Table~\ref{tab:matched}). This diagnostic compares frame locations while holding each video's summary length fixed to OccSum's output.

\subsection{Budgeted summarization across VLMs}

At $K=64$, OccSum improves over Uniform in 9/12 combinations, including all four VLMs on Video-MME, with a mean gain of 0.76 points (Table~\ref{tab:main}). Using a question-independent summary, it exceeds BOLT, AdaQ, and MaxInfo in 8/12 combinations each, and LMSKE in all 12. Uniform scores higher for Qwen2.5-VL on EgoSchema Full and Qwen3-VL/Qwen2.5-VL on NExT-QA. Table~\ref{tab:main} also reports duration groups and EgoSchema-500.

Video-MME and NExT-QA pair each video with multiple questions. OccSum reuses one summary across each video's questions, evaluating shared-summary utility through downstream QA accuracy. All methods use a common frame cap, with realized input sizes determined by their selection rules; OccSum returns distinct frames. Appendix~\ref{sec:eval_scope} details realized inputs (Table~\ref{tab:slots}); Appendix~\ref{sec:lmske_diagnostics} provides additional LMSKE diagnostics.

\subsection{Multi-question efficiency}
\label{sec:efficiency}

We profile four approximately ten-minute Video-MME videos with Qwen3-VL-8B on one H100, using three questions per video and three repetitions. Timing covers selection, preprocessing, and answering from predecoded candidate frames with the model loaded. Both settings cache selector features; the second enables compatible VLM-prefix reuse for every method (Table~\ref{tab:efficiency}).

\begin{samepage}
Enabling VLM-prefix reuse reduces OccSum's three-question time per video from 10.183 to 6.606 seconds for full readout, saving 3.577 seconds (35.13\%), and from 8.817 to 6.198 seconds at $K=64$, saving 2.619 seconds (29.70\%). With reuse, OccSum at $K=64$ is faster than BOLT (8.806 seconds) and AdaQ (8.575 seconds); Dense/Uniform remain fastest. Appendices~\ref{sec:efficiency_resources} and~\ref{sec:efficiency_stages} detail resource measurements and stage timings, respectively.
\par\end{samepage}

\begin{table}[!t]
\centering
\caption{\textbf{Three-question latency (s/video).} Sel./VLM: no prefix reuse, preprocessing included. $T_0/T_1$: totals without/with reuse for all methods. Protocol and complete results: Appendix~\ref{sec:efficiency_details}, Table~\ref{tab:efficiency_latency}; stage breakdowns: Appendix~\ref{sec:efficiency_stages}.}
\label{tab:efficiency}
\setlength{\tabcolsep}{3pt}
\renewcommand{\arraystretch}{1.00}
\begin{tabular*}{\linewidth}{@{\extracolsep{\fill}}lrrrr@{}}
\toprule
Method & Sel. & VLM & $T_0$ & $T_1$ \\
\midrule
\multicolumn{5}{l}{\textit{Full readout}} \\
Dense & 0.000 & 8.401 & 8.405 & 3.039 \\
MaxInfo ($\tau=0.10$) & 4.676 & 7.437 & 12.117 & 7.395 \\
LMSKE & 6.083 & 4.488 & 10.574 & 7.781 \\
\textbf{OccSum} & 4.530 & 5.650 & 10.183 & 6.606 \\
\midrule
\multicolumn{5}{l}{\textit{Budgeted readout, $K=64$}} \\
Uniform & 0.000 & 4.305 & 4.309 & 1.637 \\
BOLT & 4.515 & 4.283 & 8.802 & 8.806 \\
AdaQ & 4.261 & 4.296 & 8.561 & 8.575 \\
MaxInfo ($\tau=0.30$) & 4.605 & 4.322 & 8.931 & 6.279 \\
LMSKE & 6.081 & 4.271 & 10.356 & 7.673 \\
\textbf{OccSum} & 4.532 & 4.282 & 8.817 & 6.198 \\
\bottomrule
\end{tabular*}
\end{table}

\subsection{Construction studies}

Residual recovery improves K64 accuracy by 0.48 points over a single $(4,2)$ pass (Table~\ref{tab:clustering}). Both two-stage settings outperform the single passes in both readouts; $(5,2)\!\rightarrow\!(2,1)$ exceeds our fixed default.

\begin{table}[H]
\centering
\caption{\textbf{Two-stage grouping.} Qwen3-VL-8B on Video-MME with the main CLIP-L/14, GPU randomized PCA24, and pre/post-L2 preprocessing. K64 averages 62.32 slots; Full uses a 2,048-frame reader cap.}
\label{tab:clustering}
\setlength{\tabcolsep}{4pt}
\renewcommand{\arraystretch}{1.08}
\begin{tabular}{@{}lrrr@{}}
\toprule
Grouping & K64 acc. & Full acc. & Full slots \\
\midrule
Single $(4,2)$ & 67.96 & 68.37 & 345.11 \\
Single $(2,1)$ & 68.15 & 68.44 & 497.68 \\
$(4,2)\!\rightarrow\!(2,1)$ & 68.44 & 68.52 & 404.84 \\
$(5,2)\!\rightarrow\!(2,1)$ & 68.70 & 68.93 & 388.62 \\
\bottomrule
\end{tabular}
\end{table}

Appendix~\ref{sec:configuration_sensitivity} reports preprocessing and descriptor sensitivity. Across these studies, occurrence decomposition and membership refinement are held fixed while grouping parameters, preprocessing, or descriptors vary.

\section{Conclusion}
\label{sec:conclusion}

We presented OccSum, a training-free framework that combines semantic structure from frozen vision encoders with temporal decomposition. Global clusters link visually related content across time, while occurrences form temporally contiguous, cluster-consistent units on the sampled timeline. Occurrence representatives provide a reference view of each appearance, and membership-guided anchors add local detail. Full and budgeted readout convert this shared memory into chronological keyframe summaries.

VideoQA experiments across three benchmarks and four VLMs demonstrate the practical utility of these occurrence-and-anchor summaries. At $K=64$, OccSum improves over Uniform in 9/12 model--benchmark combinations and outperforms the question-aware BOLT and AdaQ baselines in 8/12 combinations each. On Video-MME with Qwen3-VL-8B, full readout achieves 58.67\% mean per-video compression of the uncapped nominal 1-fps candidate pool while retaining accuracy comparable to Dense.

Like MaxInfo, OccSum constructs question-agnostic summaries that support repeated use of the same video input. With the answering model and processed video prefix fixed, shared visual processing and compatible KV-prefix reuse amortize computation across questions. In the four-video H100 case study, enabling reuse reduces OccSum's three-question total time by 35.13\% for full readout and 29.70\% at $K=64$.

Descriptor comparisons show that downstream accuracy varies with the chosen vision encoder, whose representations supply the semantic distinctions used for grouping and refinement. The occurrence memory exposes temporal intervals and representatives for standalone occurrence-based scene decomposition and video summarization, while the same readouts provide compact original-frame inputs to existing VLMs. OccSum thus connects reusable video organization with practical frame selection for multimodal reasoning.

\bibliographystyle{ieeenat_fullname}
\bibliography{references}

\onecolumn
\appendix
\section{Additional experimental details and results}
\label{sec:extra_protocol}

\subsection{Evaluation scope and input accounting}
\label{sec:eval_scope}

The main tables use one recorded run per method, model, and benchmark. Video-MME provides 2,700 questions over 900 videos (three per video); NExT-QA's public multiple-choice validation set has 4,996 questions over 570 videos (8.76 per video on average)~\cite{videomme,nextqa}. OccSum reuses each video's selected frames across its questions. EgoSchema Full reports the completed server submission score from 5,031 predictions and is used in the main comparison. The public 500-question subset is also shown for reference. Avg-3 averages Video-MME Overall, EgoSchema Full, and NExT-QA; EgoSchema-500 and Video-MME's duration groups provide supplementary breakdowns. All differences are in percentage points unless identified as relative input reductions.

Video-MME videos span 11 seconds to one hour across six domains~\cite{videomme}. Qwen3-VL-8B supports 2,048-frame evaluation~\cite{qwen3vl}, motivating the full-readout experiment on this benchmark.

Frame counts are reported as means over prediction rows. For EgoSchema, this mean covers all 5,031 rows; the 500-question labeled subset is reported separately for accuracy. Frame slots measure the length of the supplied frame list, with each duplicate reference occupying a slot. In the K64 runs, BOLT records 11,202, 16,605, and 22,358 duplicate slots in total on Video-MME, EgoSchema, and NExT-QA, respectively, for each VLM; the main OccSum runs record zero. The realized slot counts and duplicate counts characterize each method's distinct-frame coverage under the shared cap.

\paragraph{Sampling and model interfaces.}
For the full-readout comparison in Table~\ref{tab:adaptive}, sampling grids and cap placement follow Appendix~\ref{sec:adaptive_sampling}. Under K64, OccSum uses the recorded nominal 1-fps candidate protocol. The Uniform baselines for Qwen3-VL and Qwen2.5-VL use the full-video 1-fps candidate pool; the LLaVA-Video Video-MME comparison uses this pool as well. A separate native LLaVA-Video Uniform run, which samples the full source by linspace when capped, obtains 64.19\% compared with 64.04\% for the chosen pool-based Uniform baseline. InternVL3.5 Uniform on Video-MME uses endpoint-inclusive full-source linspace and averages 64.00 slots. Its corresponding OccSum row averages 62.32. The exported method-native samplers for AdaQ and BOLT use, respectively, duration-based linspace and BOLT's duration/truncation/rounding rule.

The evaluated MaxInfo implementation uses global selection. Both MaxInfo and LMSKE use shared raw CLIP-L/14 features without PCA or L2 normalization and full-video 1-fps candidates. Under K64, their adaptive outputs are capped at 64 frames without filling unused slots; when fewer than 64 candidates are available, all candidates are returned. Their full-readout comparisons instead apply a 2,048-frame cap after selection (Appendix~\ref{sec:adaptive_sampling}).

Generation settings are held fixed across the compared selectors within each model--benchmark block. The ancillary generation settings file records the output-token limits for each model and benchmark.

\paragraph{Construction settings.}
The main setting applies L2 normalization before and after video-level GPU randomized PCA. The construction studies use paired FP16 feature extraction and FP32 feature storage, with the recorded PCA seeds. Post-only normalization variants are labeled separately. The alternative frozen feature checkpoints are \texttt{google/siglip2-base-patch16-224} and \texttt{Salesforce/blip-itm-large-coco}. Results with LLaVA projected-and-pooled features come from an earlier descriptor pipeline and runtime revision. Table~\ref{tab:grid} records these joint descriptor/runtime configurations.

The BLIP full-readout result combines 1,807 original and 893 resumed predictions after an EOF-related source fix and a successful resume-compatibility check. In the Qwen2.5-VL EgoSchema full-set submissions, AdaQ and BOLT each contain one fallback answer and LMSKE contains 15. All main OccSum full-set submissions contain zero fallback answers.

\paragraph{Additional main-result detail.}
Table~\ref{tab:main} retains all duration groups and the public EgoSchema subset alongside the three main benchmark scores. OccSum's mean gains over BOLT and AdaQ across the 12 combinations are 0.26 and 0.30 points. Against Uniform, Qwen2.5-VL decreases from 58.64\% to 58.46\% on EgoSchema Full; Qwen3-VL and Qwen2.5-VL trail by 0.22 and 0.06 points on NExT-QA.

\begin{table}[!htbp]
\centering
\caption{\textbf{Ablations on Video-MME with Qwen3-VL-8B.} K64 is budgeted readout (62.32 mean slots); Full is adaptive readout with a 2,048-frame reader cap. PCA24 throughout. The first row is the main setting; the clustering and descriptor panels retain its pre/post-L2 preprocessing.}
\label{tab:ablations}
\setlength{\tabcolsep}{4pt}
\renewcommand{\arraystretch}{1.08}
\begin{tabular*}{\linewidth}{@{\extracolsep{\fill}}llrrr@{}}
\toprule
Configuration & PCA solver & K64 acc. & Full acc. & Full slots \\
\midrule
\multicolumn{5}{l}{\textit{Preprocessing; CLIP-L/14, two passes $(4,2)\!\rightarrow\!(2,1)$}} \\
Pre- and post-PCA L2 (main) & GPU randomized & 68.44 & 68.52 & 404.84 \\
Post-PCA L2 only & GPU randomized & 67.74 & 68.59 & 402.47 \\
Pre- and post-PCA L2 & GPU full SVD & 68.19 & 69.37 & 404.76 \\
Pre- and post-PCA L2 & CPU full SVD & 68.52 & -- & -- \\
\midrule
\multicolumn{5}{l}{\textit{Clustering; CLIP-L/14, pre/post L2, GPU randomized PCA}} \\
Single pass $(4,2)$ & -- & 67.96 & 68.37 & 345.11 \\
Single pass $(2,1)$ & -- & 68.15 & 68.44 & 497.68 \\
Two passes $(4,2)\!\rightarrow\!(2,1)$ & -- & 68.44 & 68.52 & 404.84 \\
Two passes $(5,2)\!\rightarrow\!(2,1)$ & -- & 68.70 & 68.93 & 388.62 \\
\midrule
\multicolumn{5}{l}{\textit{Visual descriptors; two passes $(4,2)\!\rightarrow\!(2,1)$, pre/post L2, GPU randomized PCA}} \\
CLIP-L/14 & -- & 68.44 & 68.52 & 404.84 \\
SigLIP2-B/16 & -- & 68.30 & 68.63 & 394.22 \\
BLIP-ITM-L & -- & 67.22 & 68.00 & 406.02 \\
\bottomrule
\end{tabular*}
\par\smallskip\begin{minipage}{\linewidth} -- indicates an unavailable matched result. These are single-run comparisons; BLIP resume provenance is documented in Appendix~\ref{sec:eval_scope}.\end{minipage}
\end{table}

\begin{table}[!htbp]
\centering
\caption{\textbf{Frame locations at OccSum\textquotesingle s adaptive counts.} Qwen3-VL-8B on Video-MME. Uniform uses the per-video count $K_i$ produced by the main pre/post-L2 configuration. Uniform is count-matched to the main pre/post-L2 row; the post-only row reports a separate ablation.}
\label{tab:matched}
\setlength{\tabcolsep}{4pt}
\renewcommand{\arraystretch}{1.08}
\begin{tabular*}{\linewidth}{@{\extracolsep{\fill}}lrr@{}}
\toprule
Selection & Acc. & Mean slots \\
\midrule
Uniform using OccSum\textquotesingle s $K_i$ & 68.59 & 404.84 \\
OccSum, pre/post L2 (main) & 68.52 & 404.84 \\
OccSum, post-only L2 (ablation) & 68.59 & 402.47 \\
\bottomrule
\end{tabular*}
\end{table}

\begin{table}[!htbp]
\centering
\caption{\textbf{Realized input under the 64-frame cap.} Mean frame slots per prediction; duplicates, when present, count as input slots.}
\label{tab:slots}
\setlength{\tabcolsep}{4pt}
\renewcommand{\arraystretch}{1.08}
\begin{tabular}{@{}lrrr@{}}
\toprule
Method & Video-MME & Ego-Full & NExT-QA \\
\midrule
Uniform & 62.32 & 63.98 & 39.21 \\
AdaQ & 60.32 & 63.97 & 38.35 \\
BOLT & 62.24 & 63.98 & 38.54 \\
MaxInfo & 61.54 & 63.93 & 38.00 \\
LMSKE & 48.42 & 2.90 & 25.37 \\
OccSum & 62.32 & 63.98 & 39.21 \\
\bottomrule
\end{tabular}
\par\smallskip\begin{minipage}{\linewidth} The values apply to all four VLMs, except InternVL3.5 Uniform on Video-MME (64.00 slots). EgoSchema means cover all 5,031 prediction rows. OccSum records zero duplicate slots.\end{minipage}
\end{table}

\subsection{Frame locations at OccSum's adaptive counts}
\label{sec:matched_count_details}

To examine frame locations conditional on adaptive output sizes, Table~\ref{tab:matched} supplies Uniform with the per-video counts $K_i$ produced by the main pre/post-L2 OccSum configuration. Uniform obtains 68.59\% and OccSum 68.52\%, both averaging 404.84 slots under a 2,048-frame reader cap: a gap of two net correct answers across 2,700 questions. This diagnostic holds each video's output count fixed to OccSum's $K_i$ and compares frame locations through aggregate single-run accuracy. The post-only variant is included as a separate configuration with its own output counts. The main full-readout comparison evaluates each pipeline at its adaptive output size, jointly reporting accuracy and input slots against Dense.

\subsection{Feature and support-parameter sensitivity}
\label{sec:configuration_sensitivity}

\paragraph{Normalization and PCA.}
Removing pre-PCA L2 lowers K64 accuracy by 0.70 points and slightly improves full-readout accuracy (Table~\ref{tab:ablations}). Replacing randomized PCA with GPU full SVD also improves full-readout accuracy while reducing K64 accuracy. The relative performance of preprocessing settings therefore depends on the readout. Table~\ref{tab:preprocessing} extends the comparison across VLMs.

\paragraph{Visual representations.}
At fixed pre/post L2 and clustering settings, CLIP-L/14 and SigLIP2-B/16~\cite{siglip2} perform similarly, while BLIP-ITM-L~\cite{occsum_blip} yields lower accuracy in both modes (Table~\ref{tab:ablations}). Occurrence construction thus operates on multiple frozen descriptor pipelines, with representation-dependent accuracy. All descriptor variants retain the same temporal decomposition and membership-guided refinement.

\begin{table}[!htbp]
\centering
\caption{\textbf{Extended feature and support-parameter study.} All rows use K64, post-PCA L2 only, and randomized PCA24. A pair $a/b$ denotes (minimum cluster size, minimum samples); the arrow separates primary and residual passes. Avg-3 uses Video-MME Overall, EgoSchema Full, and NExT-QA.}
\label{tab:grid}
\setlength{\tabcolsep}{4pt}
\renewcommand{\arraystretch}{1.08}
\begin{tabular*}{\linewidth}{@{\extracolsep{\fill}}llrrrrr@{}}
\toprule
Descriptor & Parameters & Video-MME & Ego-500 & Ego-Full & NExT-QA & Avg-3 \\
\midrule
\multicolumn{7}{l}{\textbf{Qwen3-VL-8B}} \\
CLIP-L/14 & $4/2\!\rightarrow\!2/1$ & 67.74 & 69.20 & 69.65 & 83.39 & 73.59 \\
CLIP-L/14 & $4/2\!\rightarrow\!2/2$ & 67.74 & 69.80 & 69.67 & 83.33 & 73.58 \\
CLIP-L/14 & $5/2\!\rightarrow\!2/1$ & 68.37 & 70.00 & 69.35 & 83.25 & 73.66 \\
CLIP-L/14 & $5/2\!\rightarrow\!2/2$ & 68.26 & 69.60 & 69.57 & 83.31 & 73.71 \\
LLaVA projected/pooled & $4/2\!\rightarrow\!2/1$ & 67.70 & 69.40 & 69.47 & 83.19 & 73.45 \\
LLaVA projected/pooled & $4/2\!\rightarrow\!2/2$$^{\dagger}$ & 67.67 & 69.60 & 69.27 & 83.19 & 73.37 \\
LLaVA projected/pooled & $5/2\!\rightarrow\!2/1$ & 67.74 & 69.00 & 69.31 & 83.21 & 73.42 \\
LLaVA projected/pooled & $5/2\!\rightarrow\!2/2$ & 67.74 & 68.20 & 69.09 & 83.13 & 73.32 \\
\midrule
\multicolumn{7}{l}{\textbf{Qwen2.5-VL-7B}} \\
CLIP-L/14 & $4/2\!\rightarrow\!2/1$ & 63.04 & 60.00 & 58.22 & 81.79 & 67.68 \\
CLIP-L/14 & $4/2\!\rightarrow\!2/2$ & 62.93 & 60.60 & 58.74 & 81.63 & 67.76 \\
CLIP-L/14 & $5/2\!\rightarrow\!2/1$ & 62.59 & 60.60 & 58.64 & 81.77 & 67.66 \\
CLIP-L/14 & $5/2\!\rightarrow\!2/2$ & 62.85 & 60.80 & 58.60 & 81.61 & 67.68 \\
LLaVA projected/pooled & $4/2\!\rightarrow\!2/1$ & 62.85 & 58.20 & 58.10 & 81.59 & 67.51 \\
LLaVA projected/pooled & $4/2\!\rightarrow\!2/2$$^{\dagger}$ & 62.85 & 59.00 & 58.38 & 81.73 & 67.65 \\
LLaVA projected/pooled & $5/2\!\rightarrow\!2/1$ & 63.11 & 59.40 & 58.34 & 81.61 & 67.68 \\
LLaVA projected/pooled & $5/2\!\rightarrow\!2/2$ & 63.74 & 59.00 & 58.36 & 81.75 & 67.95 \\
\midrule
\multicolumn{7}{l}{\textbf{LLaVA-Video-7B}} \\
CLIP-L/14 & $4/2\!\rightarrow\!2/1$ & 64.67 & 57.60 & 57.54 & 83.99 & 68.73 \\
CLIP-L/14 & $4/2\!\rightarrow\!2/2$ & 64.52 & 58.60 & 57.70 & 84.01 & 68.74 \\
CLIP-L/14 & $5/2\!\rightarrow\!2/1$ & 64.59 & 58.60 & 57.56 & 83.99 & 68.71 \\
CLIP-L/14 & $5/2\!\rightarrow\!2/2$ & 64.67 & 57.00 & 57.70 & 84.01 & 68.79 \\
LLaVA projected/pooled & $4/2\!\rightarrow\!2/1$ & 64.37 & 58.60 & 57.52 & 84.03 & 68.64 \\
LLaVA projected/pooled & $4/2\!\rightarrow\!2/2$$^{\dagger}$ & 64.74 & 59.60 & 57.62 & 83.97 & 68.78 \\
LLaVA projected/pooled & $5/2\!\rightarrow\!2/1$ & 64.74 & 58.00 & 57.30 & 84.03 & 68.69 \\
LLaVA projected/pooled & $5/2\!\rightarrow\!2/2$ & 64.93 & 60.00 & 57.60 & 83.91 & 68.81 \\
\bottomrule
\end{tabular*}
\par\smallskip\begin{minipage}{\linewidth} The LLaVA feature runs and CLIP runs have different recorded runtime source digests. The $^{\dagger}$ rows use an earlier source revision still. The rows compare these descriptor/runtime configurations. The $(4,2)\!\rightarrow\!(2,1)$ pair matches the main support parameters; the auxiliary grid uses post-only L2.\end{minipage}
\end{table}

\paragraph{Extended parameter grid.}

Table~\ref{tab:grid} reports post-only-L2 K64 results for three VLMs with primary support $(4,2)$ or $(5,2)$ and residual support $(2,1)$ or $(2,2)$. These runs change normalization relative to the main setting. The LLaVA-feature rows jointly change the descriptor pipeline and runtime source. The separate InternVL3.5 $(5,2)\!\rightarrow\!(4,1)$ setting appears in Table~\ref{tab:preprocessing}.

\begin{table}[!htbp]
\centering
\caption{\textbf{Preprocessing and additional support settings across answering VLMs.} K64, CLIP-L/14, PCA24, and $(4,2)\!\rightarrow\!(2,1)$ unless stated otherwise. Avg-3 uses Video-MME Overall, EgoSchema Full, and NExT-QA; it is unavailable when the full-set server score is missing.}
\label{tab:preprocessing}
\setlength{\tabcolsep}{4pt}
\renewcommand{\arraystretch}{1.08}
\begin{tabular*}{\linewidth}{@{\extracolsep{\fill}}llrrrrr@{}}
\toprule
Normalization & PCA & Video-MME & Ego-500 & Ego-Full & NExT-QA & Avg-3 \\
\midrule
\multicolumn{7}{l}{\textbf{Qwen3-VL-8B}} \\
Pre/post (main) & GPU randomized & 68.44 & 68.80 & 69.77 & 83.27 & 73.83 \\
Post only & GPU randomized & 67.74 & 69.20 & 69.65 & 83.39 & 73.59 \\
Pre/post & CPU full SVD & 68.52 & 69.00 & 69.79 & 83.29 & 73.86 \\
\midrule
\multicolumn{7}{l}{\textbf{Qwen2.5-VL-7B}} \\
Pre/post (main) & GPU randomized & 63.74 & 60.80 & 58.46 & 81.55 & 67.91 \\
Post only & GPU randomized & 63.04 & 60.00 & 58.22 & 81.79 & 67.68 \\
Pre/post & CPU full SVD & 63.07 & 60.20 & 58.16 & 81.67 & 67.63 \\
\midrule
\multicolumn{7}{l}{\textbf{LLaVA-Video-7B}} \\
Pre/post (main) & GPU randomized & 64.59 & 58.80 & 57.72 & 83.97 & 68.76 \\
Post only & GPU randomized & 64.67 & 57.60 & 57.54 & 83.99 & 68.73 \\
Pre/post & CPU full SVD & 64.30 & 58.60 & 57.90 & 84.01 & 68.73 \\
\midrule
\multicolumn{7}{l}{\textbf{InternVL3.5-8B}} \\
Pre/post (main) & GPU randomized & 66.63 & 64.00 & 60.45 & 83.59 & 70.22 \\
Post only & GPU randomized & 66.52 & 63.80 & 60.56 & 83.55 & 70.21 \\
Pre/post & CPU full SVD & 66.70 & 64.40 & 60.78 & 83.51 & 70.33 \\
Post only; $5/2\!\rightarrow\!4/1$ & GPU randomized & 66.26 & 64.60 & 60.84 & 83.53 & 70.21 \\
\bottomrule
\end{tabular*}
\end{table}

\begin{table}[!htbp]
\centering
\caption{\textbf{Readout modes at the main construction settings.} CLIP-L/14, GPU randomized PCA24, pre/post L2, and two passes $(4,2)\!\rightarrow\!(2,1)$.}
\label{tab:modes}
\setlength{\tabcolsep}{4pt}
\renewcommand{\arraystretch}{1.08}
\begin{tabular*}{\linewidth}{@{\extracolsep{\fill}}llrrrrr@{}}
\toprule
Answering VLM & Dataset & Full cap & K64 acc. & K64 slots & Full acc. & Full slots \\
\midrule
Qwen3-VL-8B & Video-MME & 2048 & 68.44 & 62.32 & 68.52 & 404.84 \\
 & EgoSchema Full & 2048 & 69.77 & 63.98 & 69.65 & 72.25 \\
 & NExT-QA & 2048 & 83.27 & 39.21 & 80.88 & 18.24 \\
\midrule
Qwen2.5-VL-7B & Video-MME & 768 & 63.74 & 62.32 & 62.85 & 329.77 \\
 & EgoSchema Full & 768 & 58.46 & 63.98 & 58.52 & 72.25 \\
 & NExT-QA & 768 & 81.55 & 39.21 & 79.72 & 18.24 \\
\midrule
LLaVA-Video-7B & Video-MME & 64 & 64.59 & 62.32 & 63.41 & 54.12 \\
 & EgoSchema Full & 64 & 57.72 & 63.98 & 57.36 & 60.45 \\
 & NExT-QA & 64 & 83.97 & 39.21 & 82.75 & 18.24 \\
\midrule
InternVL3.5-8B & Video-MME & 153 & 66.63 & 62.32 & 64.33 & 111.04 \\
 & EgoSchema Full & 64 & 60.45 & 63.98 & 61.00 & 60.45 \\
 & NExT-QA & 64 & 83.59 & 39.21 & 82.13 & 18.24 \\
\bottomrule
\end{tabular*}
\par\smallskip\begin{minipage}{\linewidth} EgoSchema accuracy is the full-set server score, and its frame means cover all 5,031 prediction rows. Full denotes adaptive readout with budgeted fallback at the listed cap. The listed caps specify the evaluated reader configurations.\end{minipage}
\end{table}

\subsection{Preprocessing across answering VLMs}

Table~\ref{tab:preprocessing} compares the main pre/post-L2 randomized setting with post-only and CPU full-SVD variants. PCA dimensionality remains 24. Preprocessing rankings vary with the dataset and answering model, while the main configuration remains fixed across the comparison. Missing full-set EgoSchema submissions are marked unavailable.

\subsection{Readout policies and model-reader caps}

Table~\ref{tab:modes} compares K64 with adaptive readout using the same pre/post-L2 construction. Adaptive readout returns $\mathcal{F}$ within the listed cap $H$, otherwise using budgeted readout with $K=H$. All summaries in the main Video-MME run fit within $H=2{,}048$. On NExT-QA, full readout averages 18.24 slots, whereas K64 returns $\min(64,T)$, averaging 39.21, through coverage and completion. K64 has higher accuracy for all four VLMs. This comparison evaluates the two complete readout policies, which differ in both input length and frame identity.

\subsection{Historical adaptive-readout configurations}

Table~\ref{tab:historical} reports earlier post-only-L2 configurations with their sampling rates, PCA solvers, support settings, and reader caps. The earlier Qwen3-VL Video-MME configuration uses CPU full-SVD PCA and no explicit reader cap, obtaining 68.70\% with 402.88 slots. The main pre/post-L2, GPU-randomized configuration uses a reader cap and obtains 68.52\% with 404.84 slots.

\begin{table}[!htbp]
\centering
\caption{\textbf{Additional historical adaptive-readout configurations.} All use post-PCA L2 only. CPU-SVD rows use $(4,2)\!\rightarrow\!(2,1)$; other CLIP rows use randomized PCA and the displayed support parameters.}
\label{tab:historical}
\setlength{\tabcolsep}{4pt}
\renewcommand{\arraystretch}{1.08}
\begin{tabular*}{\linewidth}{@{\extracolsep{\fill}}lllrrr@{}}
\toprule
Answering VLM & Dataset & Feature / sampling / clustering & Cap & Acc. & Slots \\
\midrule
Qwen3-VL-8B & Video-MME & CLIP, 1 fps, CPU SVD & None & 68.70 & 402.88 \\
Qwen2.5-VL-7B & Video-MME & CLIP, 1 fps, CPU SVD & None & 62.96 & 402.88 \\
InternVL3.5-8B & Video-MME & CLIP, 1 fps, CPU SVD & 153 & 64.96 & 110.81 \\
Qwen2.5-VL-7B & Video-MME & CLIP, 2 fps, $8/4\!\rightarrow\!4/2$ & 768 & 63.81 & 382.98 \\
Qwen2.5-VL-7B & Video-MME & CLIP, 2 fps, $8/4\!\rightarrow\!4/4$ & 768 & 63.67 & 380.94 \\
Qwen2.5-VL-7B & Video-MME & LLaVA, 2 fps, historical & 768 & 63.78 & 374.69 \\
Qwen3-VL-8B & EgoSchema-500 & CLIP, 2 fps, $8/4\!\rightarrow\!4/2$ & None & 69.80 & 118.63 \\
Qwen2.5-VL-7B & EgoSchema-500 & CLIP, 2 fps, $8/4\!\rightarrow\!4/2$ & None & 59.80 & 118.63 \\
Qwen3-VL-8B & NExT-QA & CLIP, 2 fps, $8/4\!\rightarrow\!4/2$ & None & 81.24 & 32.18 \\
Qwen2.5-VL-7B & NExT-QA & CLIP, 2 fps, $8/4\!\rightarrow\!4/2$ & None & 80.56 & 32.18 \\
LLaVA-Video-7B & NExT-QA & CLIP, 2 fps, $8/4\!\rightarrow\!4/2$ & None & 82.99 & 32.18 \\
\bottomrule
\end{tabular*}
\par\smallskip\begin{minipage}{\linewidth} None means that the recorded run has no explicit frame cap; -- is an unreported statistic. Each row defines a distinct protocol through its sampling rate, support parameters, solver, source revision, and reader constraints.\end{minipage}
\end{table}

\subsection{LMSKE selection on EgoSchema}
\label{sec:lmske_diagnostics}

\begin{table}[!htbp]
\centering
\caption{\textbf{LMSKE selection stages on EgoSchema.} Means over 5,031 videos; 1-fps candidates and a 64-frame cap.}
\label{tab:lmske_stages}
\setlength{\tabcolsep}{4pt}
\renewcommand{\arraystretch}{1.08}
\begin{tabular*}{\linewidth}{@{\extracolsep{\fill}}lr@{}}
\toprule
Stage & Mean frames \\
\midrule
1-fps candidate pool & 179.78 \\
Cluster representatives & 3.29 \\
After histogram deduplication & 2.88 \\
After short-video all-frame return & 2.90 \\
\bottomrule
\end{tabular*}
\end{table}

Most reduction precedes deduplication; short-video all-frame return explains the final increase. In 81.3\% of videos, shot partitioning yields one shot. A continuous shot can contain multiple visual states.

Clustering starts with $\lfloor\sqrt{n}\rfloor$ groups for $n$ sampled candidates per shot, then merges groups and selects by silhouette score. Candidate sampling therefore affects initialization.

One example follows $180\rightarrow13\rightarrow3\rightarrow1$: candidates, initial clusters, representatives, and deduplicated frames. Four of the first five inspected single-shot videos yield two clusters. These inspected examples accompany the full-set aggregate reported in the table.

\section{Additional construction details}
\label{sec:construction_details}

\subsection{Alternative frame descriptors}
\label{sec:alternative_descriptors}
The LLaVA-Video descriptor pipeline~\cite{llavavideo} uses an adapted SigLIP tower~\cite{siglip} with the final encoder block removed and the native pooling head replaced by an identity mapping. We mean-pool its per-frame feature sequence at the configured extraction stage: $x_t=N_t^{-1}\sum_{j=1}^{N_t}h_{t,j}$, where $N_t$ is the sequence length. In the projected-and-pooled configuration, $h_{t,j}$ is taken after the frozen multimodal projector and spatial pooling. The implementation separately supports standalone SigLIP2~\cite{siglip2}, using its native attention-pooled image embedding followed by $\ell_2$ normalization. These pipelines share the per-frame descriptor interface while retaining their respective extraction operations.

\subsection{Clustering parameter convention}
Parameter pairs throughout the paper list the minimum cluster size (\texttt{min\_cluster\_size}) followed by the neighborhood-size parameter (\texttt{min\_samples}).

\subsection{Density-based membership strength}
\label{sec:membership_strength_details}
For each retained frame, $p_t\in[0,1]$ is the corresponding entry in the \texttt{probabilities\_} output of its assigning HDBSCAN pass~\cite{hdbscan,hdbscan_membership}. It measures persistence in the assigned cluster across inverse distance scales $\lambda=1/\varepsilon$, where $\varepsilon$ is the mutual-reachability threshold. Let $\lambda_t$ denote frame $t$'s point-exit level and $\lambda_c^{\mathrm{end}}$ the selected cluster's maximum outgoing level in the condensed tree. For finite $\lambda_t$ and $0<\lambda_c^{\mathrm{end}}<\infty$, the implementation computes~\cite{occsum_hdbscanTreeImplementation}
\begin{equation}
 p_t=\frac{\min(\lambda_t,\lambda_c^{\mathrm{end}})}{\lambda_c^{\mathrm{end}}}.
 \label{eq:membership_strength}
\end{equation}
Noise points receive zero; the library handles degenerate and infinite levels. Frames persisting to or beyond the selected cluster's end level receive strength one. Refinement compares these normalized strengths within each occurrence.

\subsection{Worked temporal scan}
\label{sec:temporal_scan_example}
For example, consider successive strengths $(0.68,0.76,0.80,0.74,0.67,0.62)$ with the third frame as medoid. At $\delta=0.10$, the left scan accepts frame 1, and the right scan accepts frame 5. Frame 6 is then skipped because its difference from the updated anchor is $|0.62-0.67|=0.05$.

\subsection{Duration as an allocation prior}
\label{sec:duration_prior}
Longer occurrences cover more of the sampled timeline, motivating higher priority when the budget cannot retain every occurrence. Studies of edited films also associate shot duration with the presentation of narrative context and with pacing~\cite{cutting2015space,cutting2016pace}, providing supporting intuition for using duration as an organizational cue. In OccSum, this prior operates on the constructed occurrences: it prioritizes longer uncovered intervals and guides refinement according to remaining temporal spans. During refinement, remaining temporal span allocates slots among the available directional chains.

\subsection{Exact budget allocation and completion}
\label{sec:budget_allocation}

\textbf{Semantic coverage ($k<C$).} Prioritize the largest groups by ranking clusters by retained support $n_c=|A_c|$ and select $m_c$ from each of the top $k$ clusters. Cluster identifiers break support ties.

\textbf{Occurrence coverage ($C\leq k<O$).} First select every global cluster medoid. An occurrence is covered if it contains a selected frame. Rank the uncovered occurrences by decreasing length, breaking ties by their starting index and then cluster identifier, and add their occurrence medoids until $k$ frames are selected.

\textbf{Local refinement ($k\geq O$).} First select every occurrence medoid. Allocate additional slots along the stored chains, prioritizing occurrences with larger remaining temporal spans on sides that still contain candidates. For occurrence $o$ and direction $\sigma\in\{-,+\}$, maintain the selected frontier $f_{o,\sigma}$, initially $m_o$. If the chain has an available next candidate, define its remaining span as
\begin{equation}
 r_{o,\sigma}=|b_{o,\sigma}-f_{o,\sigma}|,
 \quad b_{o,-}=s_o,\quad b_{o,+}=e_o;
 \label{eq:remaining_span}
\end{equation}
otherwise set $r_{o,\sigma}=0$. Define the dynamic occurrence priority as $P_o=r_{o,-}+r_{o,+}$. Select the occurrence with the largest $P_o$ and advance the chain on its larger-span side. Occurrence ties favor earlier intervals, and direction ties favor the left side. After accepting the chain head, update its frontier and recompute the priority. This preserves the order of accepted anchors along each direction.

Let $S$ be the current selected index set. If refinement candidates are exhausted before reaching $k$, add unselected source frames by temporal farthest-first completion, adapting the classical farthest-first rule~\cite{occsum_gonzalez1985clustering} to sampled time indices:
\begin{equation}
 t^{\star}=\arg\max_{t\in\{1,\ldots,T\}\setminus S}\min_{j\in S}|t-j|.
 \label{eq:temporal_fill}
\end{equation}
Ties favor earlier indices; completion may include unresolved noise. With no occurrence, select uniformly; when $K\geq T$, return all sampled frames. The output contains exactly $\min(K,T)$ distinct frames. Overflow uses these same rules with $K=H$.

\section{Global MaxInfo configurations and adaptive output sizes}
\label{sec:maxinfo_sensitivity}

We compare two global MaxInfo full-readout configurations on Qwen3-VL-8B using all 900 Video-MME videos and 2,700 questions, with target rank $r=8$. The earlier configuration uses rectangular MaxVol tolerance $\tau=0.30$, and the updated configuration uses $\tau=0.10$. Table~\ref{tab:maxinfo_sensitivity} reports accuracy, correct-answer totals, and mean input sizes by duration group. Table~\ref{tab:adaptive_complete} includes both configurations in the complete full-readout comparison; the K64 configurations are reported separately in Table~\ref{tab:main}.

\begin{table}[!ht]
\centering
\caption{\textbf{Global MaxInfo full-readout results on Video-MME.} Both settings use Qwen3-VL-8B, rank $r=8$, and a 2,048-frame reader cap. Accuracy is in percent; frame counts are means. The updated setting ($\tau=0.10$) is used in Table~\ref{tab:adaptive}.}
\label{tab:maxinfo_sensitivity}
\setlength{\tabcolsep}{7pt}
\renewcommand{\arraystretch}{1.12}
\begin{tabular*}{\linewidth}{@{\extracolsep{\fill}}lrrrcrrr@{}}
\toprule
& \multicolumn{3}{c}{Earlier: $\tau=0.30$} && \multicolumn{3}{c}{Updated: $\tau=0.10$} \\
\cmidrule(lr){2-4}\cmidrule(l){6-8}
Duration & Accuracy & Correct / total & Frames && Accuracy & Correct / total & Frames \\
\midrule
Short & 79.11 & 712 / 900 & 56.54 && 79.22 & 713 / 900 & 81.08 \\
Medium & 64.00 & 576 / 900 & 84.45 && 69.56 & 626 / 900 & 410.41 \\
Long & 55.56 & 500 / 900 & 89.00 && 56.33 & 507 / 900 & 676.11 \\
\midrule
Overall & 66.22 & 1,788 / 2,700 & 76.66 && 68.37 & 1,846 / 2,700 & 389.20 \\
\bottomrule
\end{tabular*}
\end{table}

\paragraph{Updated selection and inference settings.}
Both configurations use the uncapped fixed-stride nominal 1-fps candidate grid defined in Appendix~\ref{sec:adaptive_sampling}. The updated selector uses \texttt{openai/clip-vit-large-patch14} at 224-pixel resolution, extracting features in FP16 and storing them in FP32. Features are not centered or L2-normalized, and cached PCA features are not reused. SVD is computed on the CPU in FP32; the selection matrix consists of the first $r$ columns of the left singular vectors $U$, with the target rank limited by numerical rank. Global rectangular MaxVol selection is performed independently for each video.

Both configurations apply a 2,048-frame reader cap after selection; all selected frames fit within this cap and are read. The updated configuration selects 12--763 frames per video. Inference uses \texttt{Qwen/Qwen3-VL-8B-Instruct} in BF16 with FlashAttention~2 and explicit timestamps of the original video frames. Decoding is greedy, with \texttt{do\_sample=false} and \texttt{temperature=0}. The ancillary generation settings file records the decoding settings for the updated configuration. With three questions per video and the same question-agnostic selection for all three, the mean selected-frame count per video equals the mean supplied slots per prediction.

\paragraph{Accuracy and compression depend on the configuration.}
The $\tau=0.10$ configuration obtains 68.37\% overall accuracy versus 66.22\% for $\tau=0.30$ (+2.15 points; 58 additional net correct answers), with mean input size increasing from 76.66 to 389.20 frames, approximately $5.08\times$. The largest observed accuracy difference is on medium-duration videos (+5.56 points). Mean per-video algorithm compression changes from 67.94\% to 29.40\%, and total input-frame reduction changes from 92.49\% to 61.89\% (Table~\ref{tab:compression_weighting}). These two configured operating points jointly characterize accuracy and output size, with the lower-tolerance configuration retaining more frames and achieving higher recorded accuracy.

At the updated operating point, OccSum obtains 68.52\% with 404.84 slots, compared with 68.37\% and 389.20 for MaxInfo. The observed overall gap is 0.15 points (four net correct answers), with 15.64 more mean slots for OccSum. OccSum has higher long-video accuracy (59.00\% versus 56.33\%), while MaxInfo has higher short- and medium-video accuracy. These are single-run outcomes at different adaptive input sizes.

\section{Full-readout sampling and algorithm compression}
\label{sec:adaptive_sampling}

Tables~\ref{tab:adaptive} and~\ref{tab:adaptive_complete} use two sampling protocols. Let $N$ be the number of source frames, $f$ the average source frame rate, and $H=2{,}048$ the input-frame cap. Dense (uniform 1-fps sampling) first sets $M=\min(\operatorname{round}(N/f),H)$ and then rounds the $M$ endpoint-inclusive linspace positions between $0$ and $N-1$. The cap therefore determines the sampling grid itself. For long videos, this grid is sparser than one frame per second.

OccSum, both global MaxInfo settings, and LMSKE instead set $s=\max(1,\operatorname{round}(f))$ and use the full candidate grid $\{0,s,2s,\ldots\}\cap[0,N)$. This grid starts at frame zero and does not force inclusion of the final frame. Its nominal 1-fps spacing is actually $s/f$ seconds. Candidate pools are not truncated at $H$; the cap applies after algorithmic selection. LMSKE's shot partitioning is used in subsequent selection. Table~\ref{tab:adaptive_sampling} summarizes these distinctions, which concern the full-readout experiment and do not redefine the separate K64 protocols.

\begin{table}[!ht]
\centering
\caption{\textbf{Sampling and cap placement for Tables~\ref{tab:adaptive} and~\ref{tab:adaptive_complete}.} Every method spans the full source video using the method-specific grid listed below.}
\label{tab:adaptive_sampling}
\setlength{\tabcolsep}{6pt}
\renewcommand{\arraystretch}{1.15}
\begin{tabularx}{\linewidth}{@{}
  >{\raggedright\arraybackslash}p{0.29\linewidth}
  >{\raggedright\arraybackslash}X
  >{\raggedright\arraybackslash}p{0.29\linewidth}
@{}}
\toprule
Method & Sampling grid & Position of the 2,048-frame cap \\
\midrule
Dense & Rounded linspace, $M=\min(\operatorname{round}(N/f),H)$ & Before grid generation \\
OccSum & $0,s,2s,\ldots<N$ & After algorithmic selection \\
MaxInfo ($r=8$, $\tau\in\{0.10,0.30\}$) & $0,s,2s,\ldots<N$ & After algorithmic selection \\
LMSKE & $0,s,2s,\ldots<N$ & After algorithmic selection \\
\bottomrule
\end{tabularx}
\end{table}

\paragraph{Candidate counts and input counts.}
OccSum, both MaxInfo settings, and LMSKE share mean uncapped candidate counts of 81.08, 517.00, and 2,465.40 for Short, Medium, and Long videos, respectively; the overall mean is 1,021.16. Table~\ref{tab:adaptive_complete} reports actual frames supplied to the answering model separately from algorithm compression. OccSum and both MaxInfo configurations read every selected frame within $H$. MaxInfo with $\tau=0.10$ selects 12--763 frames per video. LMSKE's aggregate export provides final input counts; its per-video cap-activation frequency is unreported.

\paragraph{Mean per-video algorithm compression.}
For video $i$, let $T_i$ be its uncapped candidate count and $S_i$ its algorithm-selected count before the reader cap. For a duration group $G$, we report
\begin{equation}
C_G=\frac{100}{|G|}\sum_{i\in G}\left(1-\frac{S_i}{T_i}\right).
\label{eq:algorithm_compression}
\end{equation}
Each video receives equal weight. Algorithm compression measures selection before the reader cap. Dense's displayed 0\% follows the convention of reporting algorithmic selection; its sampling-cap reduction belongs to candidate construction. Adaptive selectors use their own uncapped candidate pools as the compression denominators.

OccSum's 58.67\% mean per-video algorithm compression weights videos equally. Its 53.48\% reduction in mean input slots versus Dense is computed as $100(1-404.84/870.28)$ (Table~\ref{tab:adaptive_complete}) using each pipeline's input count and sampling grid. Both quantify frame-input reduction; execution time is measured separately in Appendix~\ref{sec:efficiency_details}.

\subsection{Complete full-readout results}
\label{sec:adaptive_complete}
Table~\ref{tab:adaptive_complete} expands the Overall comparison in Table~\ref{tab:adaptive} with all duration groups and the additional MaxInfo setting $\tau=0.30$.

\begin{table}[!ht]
\centering
\caption{\textbf{Complete full-readout results on Video-MME (Qwen3-VL-8B).} Frames: mean input count; Acc.: accuracy (\%); Comp.: mean per-video algorithm compression (\%), measured before the reader cap relative to uncapped candidates. Both MaxInfo settings use global selection with $r=8$; OccSum uses pre/post-L2. Table~\ref{tab:adaptive} reports Overall results for the main comparison.}
\label{tab:adaptive_complete}
\setlength{\tabcolsep}{2.5pt}
\renewcommand{\arraystretch}{1.15}
\begin{tabular*}{\linewidth}{@{\extracolsep{\fill}}l*{12}{r}@{}}
\toprule
Method & \multicolumn{3}{c}{Short} & \multicolumn{3}{c}{Medium} & \multicolumn{3}{c}{Long} & \multicolumn{3}{c}{Overall} \\
\cmidrule(lr){2-4}\cmidrule(lr){5-7}\cmidrule(lr){8-10}\cmidrule(lr){11-13}
 & Frames & Acc. & Comp. & Frames & Acc. & Comp. & Frames & Acc. & Comp. & Frames & Acc. & Comp. \\
\midrule
Dense & 80.69 & 79.67 & 0.00 & 516.81 & 69.56 & 0.00 & 2013.34 & 56.11 & 0.00 & 870.28 & 68.44 & 0.00 \\
OccSum & 34.75 & 77.78 & 57.38 & 217.35 & 68.78 & 57.63 & 962.41 & 59.00 & 61.00 & 404.84 & 68.52 & 58.67 \\
MaxInfo ($\tau=0.10$) & 81.08 & 79.22 & 0.00 & 410.41 & 69.56 & 16.50 & 676.11 & 56.33 & 71.70 & 389.20 & 68.37 & 29.40 \\
MaxInfo ($\tau=0.30$) & 56.54 & 79.11 & 26.06 & 84.45 & 64.00 & 81.50 & 89.00 & 55.56 & 96.26 & 76.66 & 66.22 & 67.94 \\
LMSKE & 19.04 & 70.22 & 75.70 & 112.50 & 65.67 & 78.44 & 483.25 & 58.44 & 80.61 & 204.93 & 64.78 & 78.25 \\
\bottomrule
\end{tabular*}
\par\smallskip\begin{minipage}{\linewidth} Dense's 0\% denotes no additional algorithmic selection and excludes its sampling-cap reduction. Frames are actual model inputs; Comp. excludes reductions caused by the reader cap.\end{minipage}
\end{table}

\paragraph{Total input-frame reduction.}
Let $I_i$ be the number of frames actually supplied to the answering model. Table~\ref{tab:compression_weighting} additionally reports
\begin{equation}
R_{\mathrm{total}}=100\left(1-\frac{\sum_i I_i}{\sum_i T_i}\right).
\label{eq:total_frame_reduction}
\end{equation}
When $I_i=S_i$, this equals a candidate-count-weighted average of per-video compression. The reader cap is inactive for OccSum and both MaxInfo runs. LMSKE's statistic includes any reduction introduced by its reader cap. The table reports aggregate reductions alongside rounded mean counts.

\begin{table}[!ht]
\centering
\caption{\textbf{Per-video compression and total input-frame reduction (\%).} Both use the uncapped fixed-stride candidates as the reference. Dense is excluded because its sampling grid differs.}
\label{tab:compression_weighting}
\setlength{\tabcolsep}{10pt}
\renewcommand{\arraystretch}{1.15}
\begin{tabular}{@{}lrr@{}}
\toprule
Method & Mean per-video compression & Total input-frame reduction \\
\midrule
OccSum & 58.67 & 60.36 \\
MaxInfo ($\tau=0.10$) & 29.40 & 61.89 \\
MaxInfo ($\tau=0.30$) & 67.94 & 92.49 \\
LMSKE & 78.25 & 79.93 \\
\bottomrule
\end{tabular}
\end{table}

\paragraph{Interpreting the duration breakdown.}
OccSum's per-video compression is 57.38\%, 57.63\%, and 61.00\% from Short to Long. MaxInfo with $\tau=0.10$ ranges from 0.00\% to 71.70\%, while $\tau=0.30$ ranges from 26.06\% to 96.26\%. Against $\tau=0.10$, OccSum has higher mean per-video compression (58.67\% versus 29.40\%) and uses 404.84 versus 389.20 mean input frames, with total input-frame reductions of 60.36\% and 61.89\%, respectively. Equal-video and candidate-weighted reductions describe complementary aspects of compression; the tables report both alongside QA accuracy.

\section{Multi-question efficiency: protocol and complete results}
\label{sec:efficiency_details}

\paragraph{Sample and configuration.}
We profile repeated answering on four original Video-MME videos with measured durations between nine and eleven minutes (dataset IDs 342, 386, 436, and 594), each retaining its three original questions. Before inference, videos were selected by proximity to 600 seconds within each topic, followed by duration-distance and video-ID ordering across topics. All runs use Qwen3-VL-8B-Instruct on one NVIDIA H100, BF16, FlashAttention~2, batch size one, a frozen video processor and prompt, and greedy generation under a frozen decoding configuration. The evaluated input modality is video only. OccSum uses the main pre/post-L2, GPU randomized PCA24, $(4,2)\!\rightarrow\!(2,1)$ configuration with pooled occurrence allocation. Methods retain their configured selector encoders; MaxInfo and LMSKE use the shared-CLIP/1-fps adaptations in our evaluation. BOLT samples with replacement and produces distinct frame slots on this sample; AdaQ uses its configured adaptive slot count under the 64-frame cap.

\paragraph{Caching and timing.}
Each method/readout/cache/video/repetition unit rebuilds its selector memory and starts with empty answer-model caches. Selector features may be reused across the three questions in both arms. With VLM reuse disabled, questions are answered independently. With reuse enabled for every method, matching video prefixes end before question tokens; each question branches independently from that prefix and generates its own answer. Frame order, timestamps, processor tensors, input tokens, and generated tokens were checked between arms. Runs are serial, in rotated method order with fixed CPU resources and three repetitions. Timing begins with candidate RGB in RAM and ends when all three answers are available. It includes image preprocessing, feature transfer, selector construction, question scoring, VLM processing, and cache management; video decoding, preloading, model loading, independent warmup, and result writes are outside this interval. Reported standard deviations summarize variation across three repetitions of the fixed four-video workload.

\begin{table}[!htbp]
\centering
\caption{\textbf{Complete latency measurements.} Seconds per video for three questions. Each cell is the mean $\pm$ sample standard deviation of three repeated four-video averages. First-Q includes the initial construction cost. Totals are measured directly and include wrapper overhead.}
\label{tab:efficiency_latency}
\setlength{\tabcolsep}{3pt}
\renewcommand{\arraystretch}{1.06}
\begin{tabular*}{\linewidth}{@{\extracolsep{\fill}}llrrrr@{}}
\toprule
Method & Reuse & Selection & VLM (3Q) & Total (3Q) & First-Q \\
\midrule
\multicolumn{6}{l}{\textit{Full readout}} \\
Dense & off & $0.000\!\pm\!0.000$ & $8.401\!\pm\!0.035$ & $8.405\!\pm\!0.035$ & $2.828\!\pm\!0.054$ \\
MaxInfo ($\tau=.10$) & off & $4.676\!\pm\!0.044$ & $7.437\!\pm\!0.017$ & $12.117\!\pm\!0.058$ & $7.157\!\pm\!0.051$ \\
MaxInfo ($\tau=.30$) & off & $4.608\!\pm\!0.017$ & $4.382\!\pm\!0.009$ & $8.993\!\pm\!0.023$ & $6.098\!\pm\!0.018$ \\
LMSKE & off & $6.083\!\pm\!0.011$ & $4.488\!\pm\!0.111$ & $10.574\!\pm\!0.120$ & $7.616\!\pm\!0.102$ \\
\textbf{OccSum} & off & $4.530\!\pm\!0.019$ & $5.650\!\pm\!0.010$ & $10.183\!\pm\!0.026$ & $6.416\!\pm\!0.021$ \\
\addlinespace[3pt]
Dense & on & $0.000\!\pm\!0.000$ & $3.036\!\pm\!0.004$ & $3.039\!\pm\!0.004$ & $2.790\!\pm\!0.004$ \\
MaxInfo ($\tau=.10$) & on & $4.683\!\pm\!0.036$ & $2.707\!\pm\!0.006$ & $7.395\!\pm\!0.032$ & $7.164\!\pm\!0.032$ \\
MaxInfo ($\tau=.30$) & on & $4.605\!\pm\!0.011$ & $1.660\!\pm\!0.007$ & $6.268\!\pm\!0.017$ & $6.098\!\pm\!0.018$ \\
LMSKE & on & $6.126\!\pm\!0.076$ & $1.651\!\pm\!0.003$ & $7.781\!\pm\!0.079$ & $7.611\!\pm\!0.078$ \\
\textbf{OccSum} & on & $4.525\!\pm\!0.010$ & $2.078\!\pm\!0.006$ & $6.606\!\pm\!0.014$ & $6.412\!\pm\!0.014$ \\
\midrule
\multicolumn{6}{l}{\textit{Budgeted readout, $K=64$}} \\
Uniform & off & $0.000\!\pm\!0.000$ & $4.305\!\pm\!0.024$ & $4.309\!\pm\!0.024$ & $1.439\!\pm\!0.004$ \\
BOLT & off & $4.515\!\pm\!0.006$ & $4.283\!\pm\!0.012$ & $8.802\!\pm\!0.010$ & $5.935\!\pm\!0.008$ \\
AdaQ & off & $4.261\!\pm\!0.044$ & $4.296\!\pm\!0.015$ & $8.561\!\pm\!0.058$ & $5.688\!\pm\!0.048$ \\
MaxInfo ($\tau=.30$) & off & $4.605\!\pm\!0.008$ & $4.322\!\pm\!0.004$ & $8.931\!\pm\!0.011$ & $6.066\!\pm\!0.009$ \\
LMSKE & off & $6.081\!\pm\!0.012$ & $4.271\!\pm\!0.014$ & $10.356\!\pm\!0.024$ & $7.513\!\pm\!0.025$ \\
\textbf{OccSum} & off & $4.532\!\pm\!0.011$ & $4.282\!\pm\!0.010$ & $8.817\!\pm\!0.014$ & $5.965\!\pm\!0.016$ \\
\addlinespace[3pt]
Uniform & on & $0.000\!\pm\!0.000$ & $1.634\!\pm\!0.056$ & $1.637\!\pm\!0.056$ & $1.470\!\pm\!0.056$ \\
BOLT & on & $4.518\!\pm\!0.006$ & $4.285\!\pm\!0.011$ & $8.806\!\pm\!0.017$ & $5.940\!\pm\!0.004$ \\
AdaQ & on & $4.280\!\pm\!0.025$ & $4.292\!\pm\!0.025$ & $8.575\!\pm\!0.041$ & $5.704\!\pm\!0.028$ \\
MaxInfo ($\tau=.30$) & on & $4.612\!\pm\!0.012$ & $1.664\!\pm\!0.066$ & $6.279\!\pm\!0.054$ & $6.111\!\pm\!0.054$ \\
LMSKE & on & $6.081\!\pm\!0.005$ & $1.590\!\pm\!0.001$ & $7.673\!\pm\!0.004$ & $7.507\!\pm\!0.004$ \\
\textbf{OccSum} & on & $4.528\!\pm\!0.009$ & $1.668\!\pm\!0.069$ & $6.198\!\pm\!0.078$ & $6.030\!\pm\!0.077$ \\
\bottomrule
\end{tabular*}
\end{table}

\subsection{Input budgets, resource usage, and partial FLOPs}
\label{sec:efficiency_resources}

In the four-video workload, full-readout OccSum supplies 233.50 frames per question compared with Dense's 599.00 frames. At $K=64$, OccSum and Uniform both supply 64 slots. Table~\ref{tab:efficiency_resources} reports these frame inputs alongside memory use, prefix hits, and partial operation counts. Full-benchmark frame means and QA accuracy are reported in the main evaluation.

Table~\ref{tab:efficiency_resources} reports GPU memory as the mean of the four per-video peaks, with each video's peak taken across its sequential stages. Allocated and reserved memory are reported separately. Partial FLOPs combine executed-module counts and cache hits with attention and PCA matrix-product estimates; CPU clustering and uninstrumented operators are outside this accounting. Input counts, hits, and reported operation counts were invariant across the three repetitions. The accompanying CSV files retain standard deviations and per-video measurements.

\begin{table}[!htbp]
\centering
\caption{\textbf{Inputs, memory, prefix hits, and partial operation counts.} Frames are per-question means. GPU memory is the mean of per-video peaks (allocated/reserved, GiB), taking the maximum across sequential stages within each video. CPU is the mean reported selector-feature cache size per video (MiB). Hits and counted/estimated TFLOPs are per video for three questions; 1 MAC = 2 FLOPs. Partial FLOPs cover instrumented modules and estimated matrix operations; CPU clustering is excluded.}
\label{tab:efficiency_resources}
\setlength{\tabcolsep}{3pt}
\renewcommand{\arraystretch}{1.06}
\begin{tabular*}{\linewidth}{@{\extracolsep{\fill}}llrrrrrr@{}}
\toprule
Method & Reuse & Frames & GPU A/R & CPU & Hits & Sel. TF & VLM TF \\
\midrule
\multicolumn{8}{l}{\textit{Full readout}} \\
Dense & off & 599.00 & 19.857/20.556 & 0.000 & 0 & 0.000 & 773.694 \\
MaxInfo ($\tau=.10$) & off & 456.75 & 20.779/21.593 & 1.755 & 0 & 97.053 & 802.549 \\
MaxInfo ($\tau=.30$) & off & 84.25 & 20.537/21.819 & 1.755 & 0 & 97.053 & 750.491 \\
LMSKE & off & 77.75 & 20.691/22.188 & 1.755 & 0 & 124.463 & 787.200 \\
\textbf{OccSum} & off & 233.50 & 20.682/21.788 & 1.883 & 0 & 97.054 & 777.939 \\
\addlinespace[3pt]
Dense & on & 599.00 & 19.857/20.339 & 0.000 & 2 & 0.000 & 261.903 \\
MaxInfo ($\tau=.10$) & on & 456.75 & 20.778/21.593 & 1.755 & 2 & 97.053 & 271.555 \\
MaxInfo ($\tau=.30$) & on & 84.25 & 20.537/21.819 & 1.755 & 2 & 97.053 & 254.073 \\
LMSKE & on & 77.75 & 20.690/22.188 & 1.755 & 2 & 124.463 & 266.350 \\
\textbf{OccSum} & on & 233.50 & 20.682/21.788 & 1.883 & 2 & 97.054 & 263.287 \\
\midrule
\multicolumn{8}{l}{\textit{Budgeted readout, $K=64$}} \\
Uniform & off & 64.00 & 19.832/20.780 & 0.000 & 0 & 0.000 & 783.135 \\
BOLT & off & 64.00 & 20.639/21.976 & 0.876 & 0 & 96.971 & 783.203 \\
AdaQ & off & 60.58 & 20.422/22.364 & 1.170 & 0 & 5.285 & 787.673 \\
MaxInfo ($\tau=.30$) & off & 64.00 & 20.638/21.976 & 1.755 & 0 & 97.053 & 783.104 \\
LMSKE & off & 60.50 & 20.658/22.177 & 1.755 & 0 & 124.463 & 782.665 \\
\textbf{OccSum} & off & 64.00 & 20.638/21.976 & 1.883 & 0 & 97.054 & 783.135 \\
\addlinespace[3pt]
Uniform & on & 64.00 & 19.832/20.780 & 0.000 & 2 & 0.000 & 264.987 \\
BOLT & on & 64.00 & 23.953/25.494 & 0.876 & 0 & 96.971 & 783.203 \\
AdaQ & on & 60.58 & 23.724/25.017 & 1.170 & 0 & 5.285 & 787.673 \\
MaxInfo ($\tau=.30$) & on & 64.00 & 20.638/21.976 & 1.755 & 2 & 97.053 & 264.976 \\
LMSKE & on & 60.50 & 20.658/22.177 & 1.755 & 2 & 124.463 & 264.826 \\
\textbf{OccSum} & on & 64.00 & 20.638/21.976 & 1.883 & 2 & 97.054 & 264.987 \\
\bottomrule
\end{tabular*}
\end{table}

Prefix reuse is enabled when processed video inputs match. All question-independent summaries obtain two prefix hits across three questions in this workload, while BOLT and AdaQ obtain zero for their question-specific selections. The memory values in Table~\ref{tab:efficiency_resources} record the configured cache policy and selected inputs for each method.

\subsection{Separating selection, preprocessing, and prefix computation}
\label{sec:efficiency_stages}

Table~\ref{tab:efficiency_stages} separates video construction and subsequent question selection from VLM preprocessing, video-prefix prefill, and question answering. OccSum's 4.530-second full-readout selection stage includes descriptor extraction, preprocessing, and summary construction.

With VLM reuse disabled, the full-readout VLM-side reduction relative to Dense comes mainly from preprocessing/cache lookup (2.964 versus 5.670 seconds), while video-prefix prefill takes 2.506 versus 2.550 seconds. Including selection, directly measured totals are 10.183 seconds for OccSum and 8.405 for Dense. With reuse enabled, these totals decrease to 6.606 and 3.039 seconds, respectively.

At K64, VLM-side times with reuse disabled are 4.282 seconds for OccSum and 4.305 for Uniform, with total times of 8.817 and 4.309 seconds. Prefix reuse lowers OccSum's total to 6.198 seconds, compared with BOLT's 8.806, AdaQ's 8.575, and Uniform's 1.637. Matching video prefixes allow question-independent summaries to share video processing across independent questions.

\begin{table}[!htbp]
\centering
\caption{\textbf{Stage timing breakdown.} Seconds per video for all three questions, averaged over the same repetitions. Build includes selector preprocessing, encoding, and method-specific construction. Q-sel. is subsequent question selection; Prep. is VLM preprocessing/cache lookup; Prefix is video-prefix prefill; Q/dec. is question prefill and generation. Values below 0.0005 seconds are displayed as $<0.001$.}
\label{tab:efficiency_stages}
\setlength{\tabcolsep}{3pt}
\renewcommand{\arraystretch}{1.06}
\begin{tabular*}{\linewidth}{@{\extracolsep{\fill}}llrrrrr@{}}
\toprule
Method & Reuse & Build & Q-sel. & Prep. & Prefix & Q/dec. \\
\midrule
\multicolumn{7}{l}{\textit{Full readout}} \\
Dense & off & $<0.001$ & $<0.001$ & 5.670 & 2.550 & 0.179 \\
MaxInfo ($\tau=.10$) & off & 4.676 & $<0.001$ & 4.661 & 2.593 & 0.180 \\
MaxInfo ($\tau=.30$) & off & 4.608 & $<0.001$ & 1.797 & 2.405 & 0.177 \\
LMSKE & off & 6.083 & $<0.001$ & 1.732 & 2.527 & 0.226 \\
\textbf{OccSum} & off & 4.530 & $<0.001$ & 2.964 & 2.506 & 0.179 \\
\addlinespace[3pt]
Dense & on & $<0.001$ & $<0.001$ & 2.021 & 0.838 & 0.176 \\
MaxInfo ($\tau=.10$) & on & 4.683 & $<0.001$ & 1.662 & 0.865 & 0.178 \\
MaxInfo ($\tau=.30$) & on & 4.605 & $<0.001$ & 0.679 & 0.803 & 0.176 \\
LMSKE & on & 6.126 & $<0.001$ & 0.631 & 0.843 & 0.176 \\
\textbf{OccSum} & on & 4.525 & $<0.001$ & 1.063 & 0.837 & 0.177 \\
\midrule
\multicolumn{7}{l}{\textit{Budgeted readout, $K=64$}} \\
Uniform & off & $<0.001$ & $<0.001$ & 1.608 & 2.519 & 0.176 \\
BOLT & off & 4.499 & 0.016 & 1.582 & 2.522 & 0.176 \\
AdaQ & off & 4.248 & 0.014 & 1.585 & 2.533 & 0.177 \\
MaxInfo ($\tau=.30$) & off & 4.605 & $<0.001$ & 1.622 & 2.520 & 0.177 \\
LMSKE & off & 6.081 & $<0.001$ & 1.571 & 2.521 & 0.177 \\
\textbf{OccSum} & off & 4.532 & $<0.001$ & 1.581 & 2.522 & 0.177 \\
\addlinespace[3pt]
Uniform & on & $<0.001$ & $<0.001$ & 0.584 & 0.874 & 0.175 \\
BOLT & on & 4.502 & 0.016 & 1.584 & 2.521 & 0.177 \\
AdaQ & on & 4.266 & 0.014 & 1.578 & 2.535 & 0.177 \\
MaxInfo ($\tau=.30$) & on & 4.612 & $<0.001$ & 0.608 & 0.841 & 0.214 \\
LMSKE & on & 6.081 & $<0.001$ & 0.572 & 0.841 & 0.175 \\
\textbf{OccSum} & on & 4.528 & $<0.001$ & 0.576 & 0.914 & 0.176 \\
\bottomrule
\end{tabular*}
\end{table}

Small gaps between summed stages and directly measured totals include wrapper overhead. The arXiv ancillary files include the measurement protocol and CSV exports for aggregate results, four-video means by repetition, per-video statistics across repetitions, and stage timings. The efficiency measurements accompany the full-benchmark accuracy and input-size results.

\end{document}